\documentclass[11pt]{article}
\usepackage[left=2.0cm,right=2.0cm,top=2.0cm,bottom=2.0cm]{geometry} 
\usepackage{amsmath,amssymb,amsthm,mathtools,mathrsfs}
\usepackage{microtype}
\usepackage{graphicx}
\usepackage{subcaption}
\usepackage{float}
\usepackage{booktabs}
\usepackage{enumitem}
\usepackage{xcolor, color}
\usepackage[colorlinks=true,linkcolor=blue!55!black,citecolor=blue!55!black,urlcolor=blue!55!black]{hyperref}
\usepackage{aliascnt}
\usepackage[nameinlink,noabbrev]{cleveref}

\allowdisplaybreaks
\setlist[enumerate]{topsep=4pt,itemsep=3pt,parsep=1pt}
\setlist[itemize]{topsep=4pt,itemsep=3pt,parsep=1pt}

\newtheorem{theorem}{Theorem}

\newaliascnt{proposition}{theorem}
\newtheorem{proposition}[proposition]{Proposition}
\aliascntresetthe{proposition}

\newaliascnt{lemma}{theorem}
\newtheorem{lemma}[lemma]{Lemma}
\aliascntresetthe{lemma}

\newaliascnt{corollary}{theorem}
\newtheorem{corollary}[corollary]{Corollary}
\aliascntresetthe{corollary}

\newaliascnt{remark}{theorem}

\aliascntresetthe{remark}

\crefname{theorem}{Theorem}{Theorems}
\Crefname{theorem}{Theorem}{Theorems}
\crefname{proposition}{Proposition}{Propositions}
\Crefname{proposition}{Proposition}{Propositions}
\crefname{lemma}{Lemma}{Lemmas}
\Crefname{lemma}{Lemma}{Lemmas}
\crefname{corollary}{Corollary}{Corollaries}
\Crefname{corollary}{Corollary}{Corollaries}
\crefname{remark}{Remark}{Remarks}
\Crefname{remark}{Remark}{Remarks}

\DeclareMathOperator{\rank}{rank}
\DeclareMathOperator{\tr}{tr}
\DeclareMathOperator{\dist}{dist}
\DeclareMathOperator{\diag}{diag}
\newcommand{\trans}{\mathsf T}
\newcommand{\R}{\mathbb R}
\newcommand{\Prob}{\mathbb P}
\newcommand{\E}{\mathbb E}
\newcommand{\ip}[2]{\left\langle  #1,#2\right\rangle}
\newcommand{\norm}[1]{\left\lVert #1\right\rVert}
\newcommand{\F}{\mathrm F}
\newcommand{\op}{\mathrm{op}}
\newcommand{\eps}{\varepsilon}

\definecolor{grape}{rgb}{0.43, 0.17, 0.71}

\newcommand{\new}[1]{{#1}}

\title{\new{Label} noise improves implicit regularization
in linear \\ networks for matrix sensing} 
\author{Arthur Stéphanovitch \and Austin Stromme\thanks{Department of Statistics, CREST, ENSAE, IP Paris. Emails: \texttt{firstname.lastname@ensae.fr}.}}
\date{}  
   
\begin{document}
\maketitle

\begin{abstract}
We study how stochasticity affects implicit regularization in two-layer linear networks for matrix sensing. We compare full-batch gradient descent with stochastic gradient descent with additional label noise, using the same data and large initialization. For a low rank target, we prove that deterministic gradient descent does not recover the true matrix, while SGD \new{with label noise} achieves recovery to arbitrarily small error. 
   The proof relies on the over-parameterization of two-layer linear networks,
   and we provide \new{empirical results studying how the effect changes with depth.}
\end{abstract}

\section{Introduction}
\label{sec:introduction}

Stochastic gradient descent (SGD) and its variants are the fundamental
algorithms underlying the success of modern machine learning. 
The standard motivation is computational: when fitting a model
over a large dataset, a full gradient is computationally intractable.
From this
point of view, the randomness of SGD is a price one pays for scalability.
However, SGD also has
a major effect on model generalization through the phenomenon
of {\it implicit regularization}:
when training over-parameterized
models with many interpolating solutions,
SGD can select
solutions which generalize well, even without explicit regularization~\cite{nakkiran2021deep}.

Although implicit regularization is empirically well-documented,
a complete theoretical account is still lacking.
We don't yet
understand the precise 
relationship between model architecture, loss, data, training
algorithm, and the resulting implicit regularization.
This theoretical gap is arguably largely due to the technical difficulty
of analytically characterizing the output of SGD training, but
even once that task has been accomplished,
one still must solve the statistical problem of going from
a regularized solution to provable generalization, which can
be highly non-trivial in general.
A prominent line of work has thus instead studied
{\it deterministic} gradient descent, linking small initialization
with implicit regularization by matrix norms~\cite{gunasekar2017}.

In this work, we consider rather the role of stochasticity
itself in implicit regularization. In particular,
we are interested in the following question:
\begin{center}
\emph{Does noise in gradient descent strengthen implicit regularization?}
\end{center}

There is theoretical evidence for an affirmative
answer to this question in the study of {\it diagonal} linear networks,
where
a linear predictor is represented as $\theta = u_+^{\odot 2}
- u_-^{\odot 2}$~\cite{pesme2021,li2022}.
In this setting, \cite{pesme2021} show that
 stochasticity changes the implicit bias and can improve generalization.  \cite{li2022} gives a particularly sharp separation for this diagonal model: even from an
 arbitrarily large initialization in the kernel regime, label noise SGD can
 move toward a sparse solution, whereas gradient descent stays close to its initialization and retains the behavior of the kernel regime. 
 Despite the relative simplicity of the diagonal linear
 network model, the resulting dynamics are complex, and these
 works leave open the question of whether the same phenomenon
 persists in more realistic
 models.

The goal of this work is to give an affirmative answer to
this question
in the setting of two-layer linear networks,
where we represent a
matrix predictor as $M=UV^{\mathsf T}$ and train the factors $U$ and $V$ rather than $M$
directly.
Compared to diagonal networks, this model incorporates
full interactions between neurons, while still avoiding
non-linear activations.
Our main result shows that SGD with label noise on two-layer
linear networks
can recover an underlying low-rank matrix with arbitrarily
small error, while deterministic gradient descent run
from the same initialization does
not achieve meaningful recovery.

\subsection{Main contributions}
\label{sec:main-contributions}

We study low-rank matrix estimation from linear observations.  The unknown parameter is a fixed rank-$r$ matrix
$M_\star\in\mathbb R^{d_1\times d_2}$, and the training data 
consists of noise-less observations
$(y_i)_{i = 1}^n = (\langle A_i, M_\star \rangle)_{i = 1}^n$ on sensing matrices $A_1, \ldots, A_n \in \R^{d_1 \times d_2}$,
with iid standard Gaussian entries.
The statistical task is to estimate $M_\star$ from these
$n$ observations in the over-parametrized regime where $n<d_1d_2$
and there are many interpolating solutions.

Because rank minimization is computationally intractable,
the classic and extensively studied approach to low-rank matrix recovery is to solve a convex
relaxation where one adds a nuclear norm
penalty as a proxy for low rank
solutions~\cite{wainwright2019high}. 
The purpose of this work is rather to understand how we can
recover $M_\star$ \emph{without} explicit regularization of this nature.

In particular, we consider estimating $M_\star$ through the linear neural network parametrization
$M=UV^{\mathsf T}$ and compare two training procedures on the \emph{same
dataset} and from the \emph{same initialization}.
The first is full-batch gradient descent on the empirical squared loss $L(U,V)=\frac{1}{2n} \sum_{i=1}^n (\langle UV^\top,A_i\rangle -y_i)^2$.  The
second is stochastic gradient descent with label noise: at every iteration it forms a gradient based on a
uniform random observation along with a fresh, independent perturbation to
the corresponding label.

We introduce the model and training dynamics formally in
Section~\ref{sec:mainresult}.  Our main theorem gives a direct separation
between deterministic and noisy training while holding the dataset,
architecture, initialization, and step size fixed.
Although it is known that with sufficiently small
initialization gradient descent can exactly recover a low-rank matrix~\cite{li2018},
to isolate the effect of noise, we study the complementary large-initialization regime, where
gradient descent does not meaningfully
recover the underlying matrix. Our main finding is that,
although gradient descent does not achieve recovery,
stochastic gradient descent
with label noise {\it does}. 
Informally, our result states the
following.

\paragraph{Theorem~\ref{thm:main} (informal).}
\emph{Let $M_\star\in\mathbb R^{d_1\times d_2}$ have rank $r$, and draw an
iid sample of $n\asymp r(d_1+d_2)$ Gaussian linear observation matrices $(A_i)_{i =1 }^n$ of size $d_1\times d_2$.
Start full-batch gradient descent and label noise SGD from the same
sufficiently large initialization.  For a sufficiently small step size,
classical gradient descent converges to an exact empirical interpolator whose
Frobenius error remains bounded away from zero.  In contrast, for every target
accuracy $\varepsilon>0$, label noise SGD with sufficiently small step size run sufficiently long, produces an
estimator whose Frobenius error is at most $\varepsilon$ with high probability.}

\vspace{1em}
This result provides strong evidence that stochasticity can improve the implicit regularization
of an over-parameterized model.
Strict improvements
in generalization due to stochasticity have been demonstrated for diagonal neural networks~\cite{li2022},
but,
to the best of our knowledge, ours is the first work to prove a strict
benefit to generalization due to stochasticity for two-layer linear networks.
In particular, while deterministic algorithms based on GD are known
to achieve recovery under small initialization~\cite{jin2023,xu2023power},
we show that label noise SGD works with essentially arbitrary
initial conditions.
As we discuss more below, this separation necessarily
uses the over-parameterization associated to the two-layer network;
in particular, it does not hold for one-layer
networks.
Furthermore,
our empirical results for linear networks with more than two layers
suggest that this implicit regularization effect seems to strengthen with depth.

\paragraph*{Organization of the paper.}
In the rest of this section,
we discuss related work. In \Cref{sec:mainresult},
we state our precise setting and main results. 
In \Cref{sec:mechanism}, we give a high-level
sketch of the proof.
In \Cref{sec:numerical-experiments}, we give experiments
verifying the main result and exploring
the effect of depth;
we give some additional
experiments in Appendix~\ref{sec:numerical-sensitivity}.
In Appendix~\ref{sec:clean},
we give all of our results for deterministic
gradient descent.
In Appendix~\ref{sec:sharpness-flow},
we give our analysis of
the sharpness flow,
and in Appendix~\ref{sec:label noise}
we show that the SGD with label noise indeed
converges to the sharpness flow
and therefore conclude~\Cref{thm:main}.
We collect standard results that are used
throughout the proofs in Appendix~\ref{sec:additional}.

\subsection{Related work}
\label{sec:related-work}

\paragraph{Noise and implicit regularization.}
A substantial line of work studies how stochasticity changes the
implicit bias of overparametrized models.
The study of label noise, in particular,
was popularized by the works~\cite{blanc2020,damian2021},
which connect persistent
label noise to flatness and Hessian-trace regularization around manifolds of
interpolating solutions. Concrete benefits for generalization
performance were first shown in the
diagonal linear network model by~\cite{pesme2021} through
an
explicit characterization of the implicit bias of stochastic gradient flow.  \cite{li2022} develops the slow-time framework that
we use and applies it to the diagonal linear network model; specifically, they show that label noise SGD can escape a 
large-initialization regime and recover a sparse predictor with
$O(\kappa\log d)$ samples, whereas gradient descent in that regime requires
$\Omega(d)$ samples.  Related work shows that structured or label noise can
favor sparse or low-complexity solutions in similar parameterizations
\cite{haochen2021,pillaudvivien2022}.  Beyond diagonal parameterizations,
\new{\cite{varre2024} contrast an SDE model
of label noise SGD with deterministic gradient flow, and show that the former has decreasing determinant while the latter has constant determinant. However,
their result does not identify which low-rank
matrices the dynamics approach, and so it is not
clear how to conclude concrete implicit regularization guarantees.
A similar result was shown in~\cite{menon2026implicit},
where the authors studied an SDE model
of SGD for over-parameterized models with group symmetries and
found a bias towards low rank matrices mediated through the orbit
volumes.
}
\new{\cite{zhang2026} propose a two-phase training dynamics for overparameterized two-layer linear networks with output dimension $1$. They show that label noise SGD escapes the lazy-training regime, and then
that deterministic gradient descent with small initialization achieves recovery.}
\cite{corlouer2026} analyze SGD in deep linear networks in the small-initialization saddle-to-saddle regime, characterizing the effects of sampling and label noise on stagewise learning dynamics.
For two-layer networks with certain non-linear activations and scalar outputs, label-noise SGD was shown to lead to a resulting sharpness flow with particularly well-behaved optimization landscape~\cite{gatmiry2024simplicity},

\paragraph{Implicit regularization for matrix factorization.}
Low-rank matrix sensing is classically recovered by nuclear-norm minimization
assuming certain sufficient conditions on the observation matrices~\cite{recht2010,candesplan2011}. 
For the factorized parameterization, \cite{gunasekar2017} proposed the well-known conjecture that deterministic gradient descent with vanishing
initialization selects a minimum-nuclear-norm solution, and significant effort has subsequently gone into studying this conjecture.
The simple nuclear-norm minimization framework was put into question by subsequent works~\cite{arora2019,razin2020}, which
promoted instead a refinement of the
conjecture to direct rank minimization.
Significant works in this direction include~\cite{li2018,li2021greedy,jin2023},
that proved recovery from small initialization and described an incremental
low-rank learning dynamics.
Notably~\cite{xu2023power} proposed
a pre-conditioned GD algorithm
\textsc{ScaledGD($\lambda$)}, and showed that
it achieves recovery of low-rank PSD matrices with
sufficiently small initialization, even without taking
a low-rank parameterization, exhibiting
an example of implicit regularization coinciding with fast algorithms.
Large
initialization has received significantly less attention; \cite{chen2024large}
analyzes a population matrix-factorization problem and shows that incremental
learning can persist in that regime. 
For $\ell_2$-regularized deep linear networks trained with SGD, a form of implicit regularization towards low rank solutions was established
by~\cite{wang2024}.
Our result deliberately works at large
initialization, where deterministic gradient descent remains close to a fixed
linearized dynamics.  This removes the usual small-initialization low-rank bias
and makes it possible to isolate the additional regularization created by
noise.

 \new{
\paragraph{Algorithms for low-rank matrix sensing.}
Leaving aside questions of implicit regularization, one 
can also consider the practical question of designing
fast algorithms to solve the low-rank matrix sensing problem.
There is a large literature on this topic, so we will
only briefly discuss some of the most relevant works.
The classical approach is based on a convex relaxation of rank minimization with the nuclear norm, which leads to a semi-definite program formulation~\cite{recht2010}.
Closer to the setting in this work, many works have developed nonconvex algorithms that directly enforce low-rank structure through the factorization $M=UV^\top$. In particular, one may take $U \in \R^{d_1 \times r}$ and $V \in \R^{d_2 \times r}$ where $r$ is an upper-bound for the rank of $M_\star$,
and then optimize over $U$ and $V$. A popular 
algorithm alternates exact
minimization over each factor, and has been shown to enjoy 
geometric convergence under a certain spectral initialization~\cite{jain2013lowrank}.
Related alternating gradient/minimization methods have also been developed for low-rank column-wise sensing, notably \textsc{AltGDmin}~\cite{nayer2023fast}.
The poor dependence of GD algorithms on the conditioning of the low-rank target has motivated the
study of GD algorithms with pre-conditioning~\cite{tong2021accelerating,xu2023power}.  
To the best of our knowledge, all
prior analyses on factorized algorithms for matrix
sensing use deterministic algorithms and either use an explicitly low-rank parameterization as in~\cite{jain2013lowrank,tong2021accelerating},
or take a small, typically structured, initialization, as in~\cite{li2018,jin2023,xu2023power}.
By contrast, our result for label noise SGD
works in the over-parameterized regime and
applies for arbitrary initialization.
}

\paragraph{Flatness and low-rank structure.}
There is also a line of work connecting
the so-called flatness of the loss landscape
to the generalization properties of the solution.
 \cite{ding2024} shows that
Hessian-trace-flat interpolators recover the ground-truth matrix in matrix and
bilinear sensing.  \cite{gatmiry2023flatness} characterizes the
corresponding flatness regularizer for matrix factorization; at depth two it is
a weighted nuclear norm. 
Similar identities appear in our proofs, see section~\ref{sec:mechanism-separation}.

\section{GD fails while label noise SGD recovers}\label{sec:mainresult}
 In this section, we state our precise setting and then give our main results.
\subsection{Matrix sensing and training dynamics}
\paragraph{Measurements.}
Let $M_\star\in\R^{d_1\times d_2}$ be a fixed nonzero matrix of rank $r$.  We observe
\[
 y_i=\ip{A_i}{M_\star},\qquad i=1,\ldots,n,
\]
where $A_i\in\R^{d_1\times d_2}$ has independent
standard Gaussian entries.  Define the sensing map
\[
 \mathcal A:\R^{d_1\times d_2}\to\R^n,
 \qquad [\mathcal A(M)]_i=\ip{A_i}{M}.
\]
\paragraph{Factorized model.}
We represent the predicting matrix as
\[
 M(U,V)=UV^{\trans},
 \qquad U\in\R^{d_1\times m},\quad V\in\R^{d_2\times m},
\]
with width $m\ge d_1+d_2$.  The empirical loss is
\begin{equation}
 L(U,V)=\frac1{2n}\norm{\mathcal A(UV^{\trans})-y}_2^2.
 \label{eq:loss}
\end{equation}
We will measure statistical recovery by relative Frobenius error:
$\|M - M_\star\|_{\F} / \|M_\star\|_{\F}$.

\paragraph{A common initialization.}
Fix any matrix $M_0\in\R^{d_1\times d_2}$ and factors
\[
 U_0\in\R^{d_1\times m},
 \qquad
 V_0\in\R^{d_2\times m},
\]
such that
\begin{equation}
 U_0V_0^{\trans}=M_0,
 \qquad
 W_0:=\begin{pmatrix}U_0\\V_0\end{pmatrix}
 \text{ has full row rank}.
 \label{eq:full-stack-init}
\end{equation}
Both algorithms start from the same initialization $(U_0,V_0)$.  In particular,
$U_0$ and $V_0$ are each full row rank.  Write
\begin{equation}
 \alpha_{\rm init}
 =\min\{\sigma_{\min}(U_0),\sigma_{\min}(V_0)\},
 \label{eq:init-scale}
\end{equation}
where $\sigma_{\min}(A)$ and $\sigma_{\max}(A)$ denote the smallest and largest singular values of $A$, respectively.
The deterministic lower bound below will additionally require
$\alpha_{\rm init}$ to be sufficiently large.  The noisy-recovery branch only
 The dependence of the deterministic
lower bound on the spectral shape is measured by
\begin{equation}
 \kappa_{\rm init}
 =\frac{\sigma_{\max}(U_0)^2+\sigma_{\max}(V_0)^2}
        {\sigma_{\min}(U_0)^2+\sigma_{\min}(V_0)^2}.
 \label{eq:init-condition-number}
\end{equation}

\paragraph{Deterministic gradient descent.}
The deterministic branch applies full-batch gradient descent to \eqref{eq:loss} with step size $\eta$ and is run to convergence.  The factor updates are
\begin{equation}
 \begin{aligned}
 (U_{k+1},V_{k+1})&=(U_k,V_k)-\eta\nabla L(U_k,V_k).
 \end{aligned}
 \label{eq:main-g}
\end{equation}

\paragraph{Label noise SGD.}
At iteration $k$, sample $i_k$ uniformly from $\{1,\ldots,n\}$ and draw an independent Rademacher perturbation $\xi_k\in\{-\sigma,+\sigma\}$.  Define
\[
 \ell_{i,\xi}(U,V)
 =\frac12\bigl(\ip{A_i}{UV^{\trans}}-y_i-\xi\bigr)^2.
\]
The factor updates are
\begin{equation} 
 \begin{aligned}
 (U_{k+1},V_{k+1})&=(U_k,V_k)-\eta\nabla\ell_{i_k,\xi_k}(U_k,V_k).
 \end{aligned}
 \label{eq:main-noisy-sgd}
\end{equation}
The underlying measurements are noiseless; only the labels used for the stochastic updates are perturbed. 
\subsection{Main separation theorem}
Our main result states that, for appropriate
step-size $\eta$, deterministic
GD from large initialization does not achieve
recovery of the low rank
matrix $M_\star$ while label noise SGD achieves
recovery from essentially arbitrary initialization.
\begin{theorem}\label{thm:main}
There exist $c,C>0$ such that if $
 Cr(d_1+d_2)\le n\le\frac{d_1d_2}{2}$, then
with probability at least $1-Ce^{-cn}$ over the sensing matrices, for every
$\eps,\delta,\sigma\in(0,1)$, the following holds from the common
initialization \eqref{eq:full-stack-init} provided  \(\eta>0\) is sufficiently small:
\begin{enumerate}[label=(\alph*)]  
 \item If \(\alpha_{\rm init}\) is sufficiently large relative to \(\kappa_{\rm init}\) and the fixed problem parameters, then deterministic full-batch gradient descent converges to an exact interpolator $\widehat M_{\rm GD}$ satisfying
 \[
  \norm{\widehat M_{\rm GD}-M_\star}_{\F}
  \ge\frac1{4\sqrt2\,\kappa_{\rm init}}\,
      \norm{M_\star-M_0}_{\F}.
 \]
 \item There exists $N_\eta<\infty$ such that label noise SGD run for $N_\eta$ iterations has terminal product $\widehat M_{\rm noise}=U_{N_\eta}V_{N_\eta}^{\mathsf T}$ satisfying
 \[
  \Prob\!\left(
  \frac{\norm{\widehat M_{\rm noise}-M_\star}_{\F}}
       {\norm{M_\star}_{\F}}
  \le\eps\right)
  \ge1-\delta.
 \]
 The probability in this display is conditional on the sensing matrices and is over the sampled indices and label perturbations.
\end{enumerate}
\end{theorem}

We emphasize that, while the conclusion for GD is specific to large initialization,
the conclusion for label noise SGD does not require large initialization: it holds rather for any fixed initialization whose stacked factor matrix \(W_0\) has full row rank.
To the best of our
knowledge, the only prior generalization guarantees for over-parameterized
matrix sensing were for \new{deterministic GD-based algorithms with small initialization~\cite{li2018,xu2023power}}, 
and thus our generalization guarantees demonstrate for the first
time that another algorithm, label noise SGD, can achieve generalization
in this regime and in fact for essentially any initialization.
\new{We remark that our proof also implies the
same conclusion for label noise SGD for any finite time interval, so long as the step-size is sufficiently small.}

We additionally note that, although the deterministic lower bound additionally requires \(\alpha_{\rm init}\) to be sufficiently large relative to \(\kappa_{\rm init}\) and the fixed problem parameters, this additional requirement places no restriction on the resulting product \(M_0 = U_0V_0^{\trans}\):  in
\cref{lem:large-initialization-construction}, we show that every fixed \(M_0\) admits
 full-stack-rank factorizations with arbitrarily large \(\alpha_{\rm init}\). 

We finally remark that the separation of~\cref{thm:main} strongly relies
on the fact that we take an over-parameterized representation
$M = UV^T$ of the matrix $M$. Indeed, as we verify in~\cref{prop:single_layer_label_noise_SGD} in Appendix~\ref{app:single-layer-SGD},
if we instead consider a single layer model where we train on $M$
directly, label noise
SGD {\it does not} achieve meaningful recovery for any step-size.
Combined with~\cref{thm:main} which establishes full recovery
for label noise SGD for two-layer linear networks, and the empirical
results in Section~\ref{sec:numerical-experiments}, this strongly
suggests that it is the combination
of label noise with over-parameterization
which leads to implicit regularization and generalization.
 
\section{Why label noise improves recovery for matrix sensing}
\label{sec:mechanism}

In this section, we give a high-level
overview of the proof
underlying~\Cref{thm:main}.
The proof proceeds by
first showing that the two algorithms
initially behave similarly, closely
tracking the continuous time gradient flow
towards an interpolating solution. But once
at the interpolating solution,
gradient descent stops moving while
label noise continuous to drive the stochastic
dynamics along the set of interpolating
solutions, eventually towards $M_\star$.

\subsection{Deterministic training selects a linearized interpolator far from the target}
\label{sec:mechanism-separation}

Let us first begin with the behavior
of over-parameterized GD under large initialization.
Write the loss directly as a function of the represented matrix,
\[
 \ell(M)=\frac1{2n}\|\mathcal A(M)-y\|_2^2,
 \qquad L(U,V)=\ell(UV^{\mathsf T}).
\]
For the analysis, it is convenient to normalize the row Grams.  Write
\begin{equation}
 \alpha=\alpha_{\rm init},\qquad
 P_0=\alpha^{-2}U_0U_0^{\mathsf T},\qquad
 Q_0=\alpha^{-2}V_0V_0^{\mathsf T}.
 \label{eq:main-normalized-grams}
\end{equation}
The initialization in \eqref{eq:full-stack-init} then defines the
positive-definite linear map
\begin{equation}
 \mathcal G_0(N)=\frac12(P_0N+NQ_0).
 \label{eq:main-G0}
\end{equation}
When $\alpha$ is large relative to the fixed normalized row Grams, the rescaled matrices
$UU^{\mathsf T}/\alpha^2$ and $VV^{\mathsf T}/\alpha^2$ move very little
during the fast fitting phase. Consequently, the product approximately
follows
\begin{equation}
 M_{k+1}
 \simeq M_k-2\alpha^2\eta\,
 \mathcal G_0\bigl(\nabla\ell(M_k)\bigr).
 \label{eq:main-linearized-product}
\end{equation}
Since $\ell$ is quadratic and $\mathcal G_0$ is fixed,
\eqref{eq:main-linearized-product} is a linear iteration in matrix space.
Its exact-fit endpoint is
\begin{equation}
 M_{\rm lin}
 =M_0+\mathcal G_0\mathcal A^*
 (\mathcal A\mathcal G_0\mathcal A^*)^{-1}
 \bigl(y-\mathcal A(M_0)\bigr).
 \label{eq:main-Mlin}
\end{equation}
Thus, at large initialization, deterministic
GD doesn't generalize because
it closely follows the
initialization-dependent linear estimator. 
In \Cref{sec:clean},
we obtain the following result,
which established part (a) of \Cref{thm:main}. 
\begin{proposition}[Deterministic training selects the linearized interpolator]
\label{prop:main-clean-linearized}
Fix a sensing instance for which $\mathcal A$ has full row rank.  Holding
$P_0,Q_0,M_0$ fixed and increasing the scale $\alpha$, for a sufficiently
small fixed effective step $2\alpha^2\eta$, the endpoint
$\widehat M_{\rm GD}$ of deterministic gradient descent satisfies
\begin{equation}
 \|\widehat M_{\rm GD}-M_{\rm lin}\|_{\F}=O(\alpha^{-2})
 \qquad\text{as }\alpha\to\infty.
 \label{eq:main-clean-close-Mlin}
\end{equation}
The same asymptotic statement holds for the endpoint of gradient flow.
Moreover, under Gaussian sensing, if $n\le d_1d_2/2$, then with high
probability
\begin{equation}
 \|M_{\rm lin}-M_\star\|_{\F}
 \ge
 \frac{1}{\sqrt 8\,\kappa_{\rm init}}
 \|M_\star-M_0\|_{\F}.
 \label{eq:main-Mlin-bad}
\end{equation}
Precise finite-$\alpha$ statements are given in
\cref{prop:clean-GD,prop:Mlin-bad}.
\end{proposition}
This result is analogous to the general kernel/lazy behavior induced by
large initialization scale in homogeneous models \cite{woodworth2020};
large-initialization matrix factorization has also been studied in
\cite{chen2024large}. The particular endpoint \eqref{eq:main-Mlin} and the
lower bound are specific to our setting.

Why can label noise SGD leave this solution? For the $i$th measurement 
define its residual
\[
 r_i(U,V)=\langle A_i,UV^{\mathsf T}\rangle-y_i.
\]
On the interpolation set
\begin{equation}
 \Gamma_y=\{(U,V):\mathcal A(UV^{\mathsf T})=y\},
 \label{eq:main-Gamma}
\end{equation}
every residual is zero. Hence deterministic gradient descent stops, and ordinary
sample-index noise also disappears: the gradient of $\frac12r_i^2$ is
$r_i\nabla r_i=0$ for every $i$. With a fresh label perturbation $\xi$,
however,
\begin{equation}
 \nabla\ell_{i,\xi}(U,V)
 =(r_i-\xi)\nabla r_i
 =-\xi\nabla r_i,
 \qquad (U,V)\in\Gamma_y.
 \label{eq:main-noise-survives}
\end{equation}
Thus interpolation is absorbing for deterministic training, but not for label noise
SGD.
In the next section, we explain how this
additional motion at interpolation leads
to implicit regularization.

\subsection{Label noise induces a slow sharpness flow}
\label{sec:mechanism-sharpness}
We now identify the dynamics that remain after interpolation. Our analysis is based on the
framework of~\cite{li2022}, which identifies
a deterministic ``slow-time" flow in the limit
as $\eta \to 0$.

Let us give a non-rigorous explanation for how these dynamics arise.
It is convenient to consider the 
map $\Phi \colon \R^{d_1 \times m} \times \R^{d_2 \times m} \to \Gamma_y$
which sends $(U, V)$ to the
endpoint of gradient flow initialized at $(U, V)$.
We will assume for simplicity that $\Phi$ is well-defined
everywhere, but in reality it only needs to be well-defined
near $\Gamma_y$.

The main idea is to track the iterates $W_k := (U_k, V_k)$ in terms of their image under $\Phi$. 
Using a Taylor expansion to second order for each coordinate of $\Phi = (\Phi_j)$, one finds that
$$
\Phi_j(W_{k + 1}) = \Phi_j(W_k) -\eta \langle \nabla \Phi_j, \nabla\ell_{i_k, \xi_k}(W_k)\rangle +
\frac{\eta^2}{2} \nabla^2\Phi_j(W_k)[\nabla\ell_{i_k, \xi_k}(W_k),
\nabla\ell_{i_k, \xi_k}(W_k)] + O(\eta^3).
$$ Taking the expectation over $i_k, \xi_k$, we obtain
$$
\E_{i_k, \xi_k}[\Phi_j(W_{k + 1})]
= \Phi_j(W_k) + \frac{\eta^2}{2n}\tr\big(\nabla^2 \Phi_j(W_k)
\sum_{i = 1}^n  ( \sigma^2  +r_i^2)\nabla r_i \nabla r_i^{\mathsf T}\big) + O(\eta^3),
$$ where the first-order term vanishes
because $\langle \nabla \Phi_j, \nabla L\rangle = 0$ since
$\Phi_j$ is constant along the gradient flow.
Differentiating this formula twice and then
considering $W \in \Gamma_y$, one can derive the formula
$$
\frac1n \tr\big(\nabla^2 \Phi_j\sum_{i = 1}^n  (\sigma^2 + r_i^2)\nabla r_i \nabla r_i^{\mathsf T}\big)=- \frac{\sigma^2}{2} \langle \nabla \Delta L, \nabla \Phi_j\rangle.
$$ Assuming that $W_k$ is approximately in $\Gamma_y$,
so that $\|W_k - \Phi_j(W_k)\| = O(\eta)$,
we find
\begin{equation}\label{eqn:approx_slow_time}
\E_{i_k, \xi_k}[\Phi_j(W_{k + 1})]
= \Phi_j(W_k) - \frac{\eta^2\sigma^2}{4} \langle \nabla \Delta L(\Phi_j(W_k)), \nabla \Phi_j(\Phi_j(W_k))\rangle + O(\eta^3).
\end{equation}
Observe that the above calculation holds even if $W_k$
is already in $\Gamma_y$. In other words, even once
the dynamics are approximately at zero-error, the label noise creates a drift along $\Gamma_y$ in the direction $-\nabla \Phi \nabla \tr(\nabla^2 L)$. 
For $W \in \Gamma_y$, 
one can further interpret the matrix $\nabla \Phi(W)$ as the projection onto the tangent space of $\Gamma_y$~\cite[Lemma 4.3]{li2022}.
Hence, in expectation, $\Phi(W_k)$ can be interpreted
as undergoing discretized gradient descent for the function $\Delta L$, constrained to $\Gamma_y$. 
Equation~\eqref{eqn:approx_slow_time}
 also shows that this motion happens at the
 slow rate $\eta^2$, which explains the time-scaling in the result below.

The main result of~\cite{li2022} (building on~\cite{Katzenberger1991})
shows that this argument
can be made rigorous in the limit
as $\eta \to 0$. We verify in Appendix~\ref{sec:label noise}
that we can apply this result to our setting
to yield the following.

\begin{proposition}[Slow-time limit of label noise SGD]
\label{prop:main-slow-flow}
Let $W_k^\eta$ be the label noise SGD iterates with step-size $\eta$.
Under the regularity conditions established in \cref{sec:label noise}, for
every fixed time $s>0$,
\begin{equation}
 W^\eta_{\lfloor s/\eta^2\rfloor}
 \;\xrightarrow[\eta\to0]{\mathbb P}\;
 Y(s),
 \label{eq:main-slow-convergence}
\end{equation}
where $Y(s)\in\Gamma_y$ solves
\begin{equation}
 \frac{dY}{ds}
 =-\frac{\sigma^2}{4}
 \operatorname{grad}_{\Gamma_y}
 \Delta L(Y)
 \qquad
 Y(0)=\Phi(W_0).
 \label{eq:main-sharpness-flow}
\end{equation}
Here $\operatorname{grad}_{\Gamma_y}$ denotes the Euclidean gradient
projected onto the tangent space of the interpolation manifold. A uniform
finite-time version is given in \cref{prop:slow-coupling}.
\end{proposition}
We call the deterministic flow in Equation~\eqref{eq:main-sharpness-flow} the sharpness flow.

To make the sharpness flow more explicit, let us now calculate the Laplacian $\nabla^2 L(Y)$.
For points $Y \in \Gamma_y$, the squared loss
$L$ has a particularly simple Hessian, namely
\[
 \nabla^2L(Y)=  \frac{1}{n}\sum_{i=1}^n
 \nabla r_i(W)\nabla r_i(W)^{\mathsf T}.
\]
To write its trace
explicitly, define
\begin{equation}
 S_L=\frac1n\sum_{i=1}^n A_iA_i^{\mathsf T},
 \qquad
 S_R=\frac1n\sum_{i=1}^n A_i^{\mathsf T}A_i,
 \label{eq:main-SL-SR}
\end{equation}
and
\begin{equation}
 J(U,V)
 =\frac12\left(
 \operatorname{tr}(U^{\mathsf T}S_LU)
 +\operatorname{tr}(V^{\mathsf T}S_RV)
 \right).
 \label{eq:main-J}
\end{equation}

We then have the useful formula
\begin{proposition}[Hessian trace]
\label{prop:main-covariance}
For every $(U,V)\in\Gamma_y$,
\begin{equation}
 \Delta L(U,V)
 =2J(U,V).
 \label{eq:main-trace-J}
\end{equation}
\end{proposition}
We give a formal proof of this result in \cref{prop:trace-Hessian}.
Taken together, \Cref{prop:main-slow-flow} and \Cref{prop:main-covariance}
reduce the study of the label noise SGD dynamics to a deterministic question: does the gradient flow of $J$
constrained to $\Gamma_y$
reach the low-rank target $M_\star$?

\subsection{Why the sharpness flow reaches the low-rank solution}
\label{sec:mechanism-low-rank}
The first step in analyzing the sharpness
flow is to
show that minimizing the sharpness $J(U, V)$ 
over $\Gamma_y$ is equivalent
to minimizing a data-dependent weighted nuclear norm.

\begin{proposition}[Sharpness and weighted nuclear norm]
\label{prop:main-weighted-nuclear}
Assume $S_L,S_R\succ0$. For every matrix $M$,
\begin{equation}
 \min_{(U,V)\in\Gamma_y}J(U,V)
 =
 \min_{\mathcal A(M)=y}
 \bigl\|S_L^{1/2}MS_R^{1/2}\bigr\|_*.
 \label{eq:main-weighted-program}
\end{equation}
In the Gaussian sensing regime of \Cref{thm:main}, if
$n\ge Cr(d_1+d_2)$, then with high probability $M_\star$ is the unique
minimizer of \eqref{eq:main-weighted-program}. See
\cref{prop:weighted-nuclear,prop:weighted-recovery}
in the Appendix for the full statements.
\end{proposition}

Because the sensing matrices have Gaussian
entries,
$\mathbb E[S_L]=d_2I_{d_1}$, 
$\mathbb E[S_R]=d_1I_{d_2}$,
and hence
the empirical matrices concentrate around these values. Therefore the
induced penalty is close to $\sqrt{d_1d_2}\,\|M\|_*$,
and thus minimizing sharpness approximately asks for a low-nuclear-norm
interpolator.

The next step is to show that the sharpness
flow
does actually converge to its global minimizer on $\Gamma_y$.
In fact, global convergence of sharpness
 minimization has been previously
 established for a two-layer
 network with a fixed second layer and certain structured
 activations~\cite{gatmiry2024simplicity}.
 The analysis in that work was based on showing that all critical points are global minimizers.
 However, as we verify in Appendix~\ref{subsec:sharpness_preliminary},
 the sharpness objective can have
 spurious constrained critical points.
 In particular, it is not convex.
We get around this issue by
a non-quantitative argument that
shows that the dynamics cannot
converge to a critical point other than $M_\star$.
We obtain the following result.

\begin{proposition}[The sharpness flow reaches the recovering solution]
\label{prop:main-sharpness-global}
Consider the high-probability Gaussian sensing event used in
\Cref{thm:main}.
The projected gradient flow
\begin{equation}
 \frac{dY}{dt}=-\operatorname{grad}_{\Gamma_y}J(Y),
 \qquad
 Y(0)=\Phi(W_0),
 \label{eq:main-J-flow}
\end{equation}
is defined for all $t\ge0$ and, writing $Y(t)=(U_t,V_t)$,
\begin{equation}
 U_tV_t^{\mathsf T}\longrightarrow M_\star.
 \label{eq:main-J-flow-target}
\end{equation}
\cref{prop:sharpness-global} proves this conclusion from any
factorization whose stacked factor matrix has full row rank.
\end{proposition}

In particular, the proof proceeds by first showing that
the dynamics eventually converge
to a constrained critical point.
Then, we show that the first-order critical point conditions imply a dichotomy: if there is no expanding direction, the
point is a global minimizer;
while otherwise the dynamics would escape,
contradicting convergence to the critical point. Because
$M_\star$ is the unique global minimizer, any incorrect critical limit must
fall into the second case. Full row rank ensures that the expanding
direction is actually present in the factors, so their norm would grow
exponentially, contradicting boundedness. The
proof also shows that the factors must be balanced;
combining with~\Cref{prop:main-weighted-nuclear}
we find that the limiting
product must be $M_\star$; 
the full argument is carried out in Appendix~\ref{sec:sharpness-flow}.

The previous two subsections prove the noisy part of
\Cref{thm:main}: \Cref{prop:main-sharpness-global} gives
a time $S$ at which the product along the sharpness flow
\eqref{eq:main-sharpness-flow} is arbitrarily close to $M_\star$, while
\Cref{prop:main-slow-flow} shows that, for small enough $\eta$,
label noise SGD at $N \simeq S/\eta^2$ is close to the same point with high
probability.

\section{Numerical experiments}
\label{sec:numerical-experiments}

\subsection{A depth-two illustration: deterministic training versus label noise SGD}
\label{sec:numexp-depth2}

We first illustrate the qualitative separation in Theorem~\ref{thm:main} on a
small synthetic matrix-sensing problem. We take $d_1=d_2=10$, rank $r=1$,
$n=45$ Gaussian measurements, and width $m=d_1+d_2=20$. The target
$M_\star$ is a random rank-one matrix normalized so that
$\|M_\star\|_{\mathrm F}=1$, and every entry of every sensing matrix $A_i$ is
sampled independently from $\mathcal N(0,1)$.
We use the common initialization $P_0=Q_0=I$ and $M_0=0$. With $\alpha=2$
and $m=d_1+d_2$, we set
\[
 U_0=\alpha\begin{bmatrix}I_{d_1}&0\end{bmatrix},
 \qquad
 V_0=\alpha\begin{bmatrix}0&I_{d_2}\end{bmatrix},
\]
so that
\[
 U_0U_0^\top=\alpha^2I_{d_1},\qquad
 V_0V_0^\top=\alpha^2I_{d_2},\qquad
 U_0V_0^\top=0=M_0.
\]
We compare full-batch
GD, ordinary single-sample SGD, and single-sample SGD with independent
Rademacher label perturbations $\xi_k\in\{-\sigma,+\sigma\}$. All three use
the same factor step size $\eta=10^{-3}$, and for label noise SGD we take
$\sigma=0.5$. Within each random instance, ordinary SGD and label noise SGD
use the same sequence of sampled measurement indices.
 
We report the deterministic training error and the
generalization error:
\[
 e_{\rm train}(M)=\frac{\|\mathcal A(M)-y\|_2}{\|y\|_2}, \qquad
 e_{\rm gen}(M)=\frac{\|M-M_\star\|_{\mathrm F}}{\|M_\star\|_{\mathrm F}}.
\] 

\begin{figure}[H]
 \centering 
 \includegraphics[width=\linewidth]{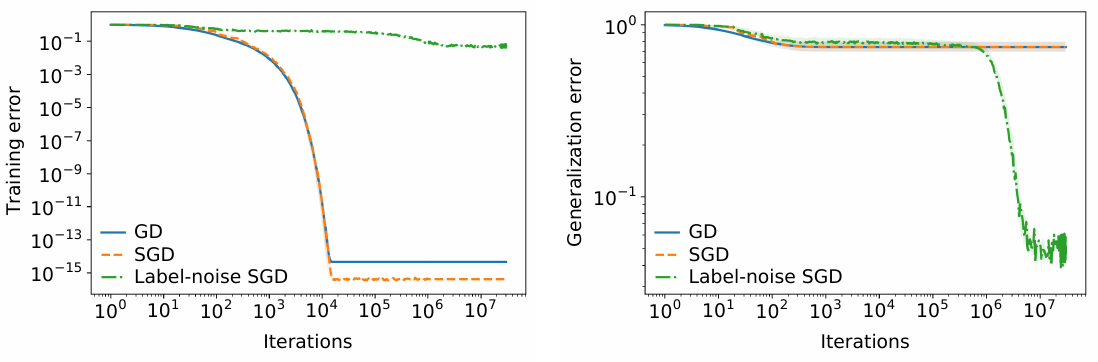}
 \label{fig:exp1-generalization}  
 \caption{Training and generalization error for two layer
 network parameterization $M = UV^\top$}
 \label{fig:exp1}
\end{figure}
Overall, the experiment displays the two stages suggested by the proof. All
three methods initially reduce the empirical residual and move toward an
interpolator. Once interpolation is reached, the sampling noise of ordinary
SGD vanishes and its predictor effectively freezes at the same solution as
full-batch GD. Persistent label noise remains active near interpolation and
induces a much slower evolution that substantially decreases the population
error.

\new{
\subsection{Effect of depth}
\label{sec:numexp-init-depth}

We next examine how network depth affects recovery, and whether the
benefit of label noise persists when training compute is matched.
We take $d_1=d_2=12$, rank $r=2$, and $n=80$ Gaussian measurements.
The target $M_\star$ has two equal nonzero singular values and is
normalized so that $\|M_\star\|_{\mathrm F}=1$.
We consider linear networks
$M=W_1\cdots W_p$ with depth $p\in\{2,3,5\}$, where each factor
is a $12\times12$ matrix. 
We use balanced initialization with the same
initial product $M_0=0.1Q/\sqrt{12}$ at every depth, where $Q$ is
a random orthogonal matrix.

We compare full-batch GD, ordinary SGD, and label noise SGD.
Within each instance and depth, all three methods use the same
initial weights and observations. For label noise SGD, we use
independent Rademacher label perturbations whose magnitude is
gradually reduced to zero to not impact final recovery.
We tune the step size separately for each method and depth.

To make the comparison fair, we consider two training budgets:
(i) the same number of updates  and
(ii) the same computational budget, estimated by counting
the number of arithmetic operations performed during training. Under the second budget, deeper networks
generally perform fewer updates.
We evaluate the final iterates on $512$ new independent instances,
sharing the target, sensing matrices, and initial product across
methods and depths. We report the median relative recovery error,
with no early stopping.

\begin{figure}[H]
    \centering
    \includegraphics[width=\linewidth]{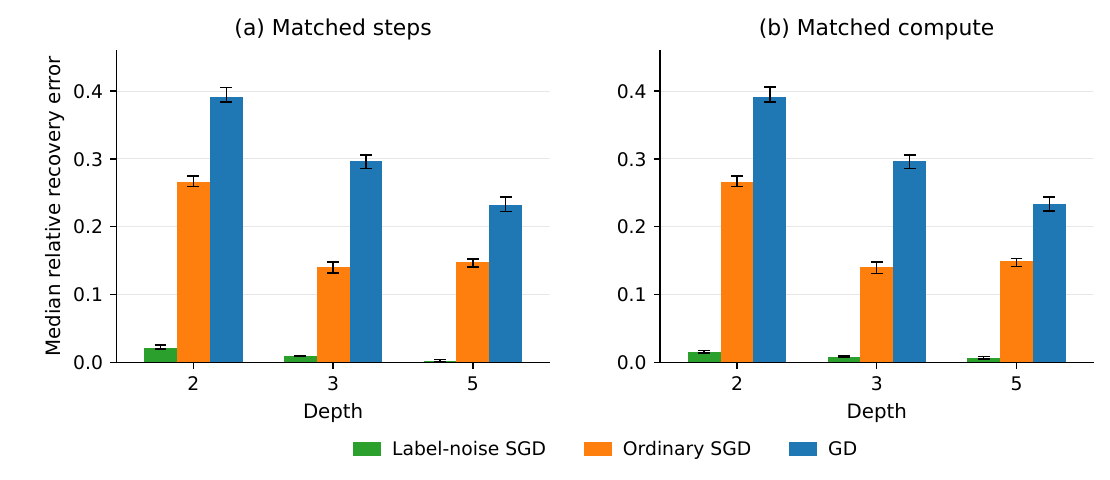}
    \caption{Recovery error for different depths.
    Left: $30{,}000$ updates per run.
    Right: $1.0368\times10^9$ estimated training FLOPs per run.
    Bars show median final relative recovery errors over $512$
    independent instances, and error bars show $95\%$ bootstrap
    confidence intervals.}
    \label{fig:exp2-depth}
\end{figure} 

\Cref{fig:exp2-depth} shows that label noise SGD achieves substantially
smaller recovery error than both GD and ordinary SGD at every depth, even when all methods are tuned separately
and given the same training budget.

}

\section{Discussion and future work}

Our results provide a first step toward understanding how noise and over-parameterization interact beyond the highly structured setting of diagonal networks. Matrix factorization remains simple enough to analyze, while already capturing interactions between parameters that are absent in diagonal models. The fact that noise can still improve recovery in this setting suggests that the phenomenon may reflect a broader principle rather than an artifact of a specific parametrization. This opens the possibility of studying the same mechanism in deeper linear networks and ultimately, in more general over-parameterized models.

Our main result for two-layer linear networks and our lower bound in \Cref{prop:single_layer_label_noise_SGD} for single-layer
linear networks suggest an interesting relationship between
depth and noise. Based on our empirical experiments,
it is possible that depth accelerates recovery.
Quantifying the effect of depth is therefore a natural next step. More broadly, this could help identify which aspects of noise-induced regularization are specific to two-layer linear networks and which persist as general principles of learning in over-parameterized models.
 
\paragraph*{AI use statement.} Generative AI tools were used to assist with drafting and refining portions of the
manuscript, the development and presentation of technical mathematical arguments,
and experiments.

\appendix

\section{Additional numerical experiments}
\label{sec:numerical-sensitivity}

In this section, we give some additional numerical experiments.
In particular, we first give additional experiments
in the setting of~\Cref{sec:numexp-depth2}, and then we 
give a complementary figure to Figure~\ref{fig:exp2-depth}.

\subsection{Experiments on initialization and noise scale}
We investigate how the recovery performance of GD and label noise SGD depends on the initialization scale and the magnitude of the injected noise. We use the same setting as in \Cref{sec:numexp-depth2}: $d_1=d_2=10$, a random rank-one target $M_\star$ normalized so that $\|M_\star\|_{\F}=1$, $n=45$ independent Gaussian sensing matrices, and width $m=20$. The observations are noiseless, with $y_i=\langle A_i,M_\star\rangle$.

We vary the initialization scale $\alpha$ through
\[
U_0=\alpha\begin{bmatrix}I_{10}&0\end{bmatrix},
\qquad
V_0=\alpha\begin{bmatrix}0&I_{10}\end{bmatrix},
\]
so that $U_0V_0^\top=0$ for every $\alpha$. We compare full-batch GD, ordinary single-sample SGD, and single-sample SGD with fresh independent label perturbations $\xi_k\in\{-\sigma,+\sigma\}$. All methods use the same step size $\eta=10^{-3}$. GD is run until the relative training error is at most $10^{-7}$, while ordinary SGD is evaluated near interpolation. Label noise SGD is evaluated after $10^7$ updates. We report the relative recovery error $e_{\rm gen}$ defined in \Cref{sec:numexp-depth2}.

\paragraph*{Effect of initialization scale.}
We first vary $\alpha$ while keeping $\sigma=0.5$ for label noise SGD. We run GD over 14 initialization scales between $0.05$ and $8$, using 16 independent target. We then compare the three methods over 14 scales between
$0.05$ and $8$, using five paired instances. We choose $N_\alpha=\lceil  10/\eta_\alpha^2\rceil$ updates so that the slow-time budget $\eta_\alpha^2N_\alpha$ remains fixed at $10$ across initialization scales.

\begin{figure}[H]
    \centering
    \includegraphics[width=\linewidth]{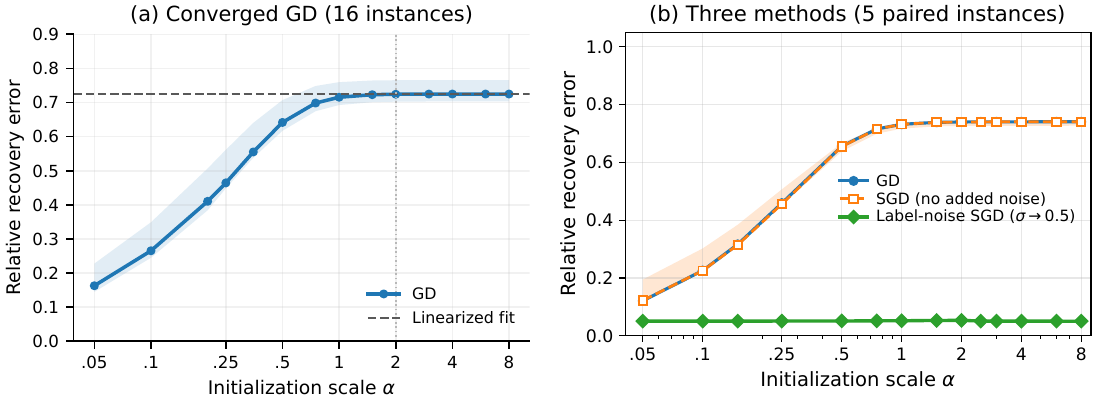} 
    \caption{Effect of initialization scale on recovery error. 
    Left: GD run to interpolation over 16 independent instances. The dashed line gives the recovery error predicted by the linearized dynamics of \Cref{prop:main-clean-linearized}.
    Right: comparison of GD, ordinary SGD, and label noise SGD with $\sigma=0.5$, using the same five instances for each method. The label noise SGD error is measured after $10^7$ updates. Curves show median errors, and shaded regions indicate interquartile ranges.}
    \label{fig:alpha-sensitivity}
\end{figure}

\Cref{fig:alpha-sensitivity} shows that GD becomes significantly worse as the initialization scale increases. Its median recovery error increases from $0.163$ at $\alpha=0.05$ to $0.642$ at $\alpha=0.5$, and reaches $0.724$ at $\alpha=2$. For larger initializations, the error remains essentially constant, with a median of $0.725$ at both $\alpha=4$ and $\alpha=8$. This agrees with \Cref{prop:main-clean-linearized}: at large initialization, GD approaches the linearized interpolator, which does not meaningfully recover the target.

In contrast, label noise SGD achieves nearly the same recovery error across all tested initialization scales. With $\sigma=0.5$, its median error remains around $0.048$ for $\alpha\in[0.05,8]$, while ordinary SGD remains close to GD. Thus, although increasing the initialization scale strongly affects the solution selected by GD, label noise SGD continues to recover the target accurately over the tested range.

\paragraph*{Effect of label noise magnitude.}
We next examine how recovery depends on the magnitude
$\sigma$ of the injected label noise. We consider two
initialization scales, $\alpha=0.25$ and $\alpha=2$,
and ten logarithmically spaced positive noise magnitudes
between $0.1$ and $5$, given by
\[
    \sigma_j=0.1\times 50^{j/9},
    \qquad j=0,\ldots,9.
\]
We use the same five target/sensing instances for both
initialization scales and all noise magnitudes.
The case $\sigma=0$ corresponds to ordinary SGD, stopped
near interpolation. For every $\sigma>0$, we report
the recovery error after $10^7$ updates.

\begin{figure}[H]
    \centering 
    \includegraphics[width=\linewidth]{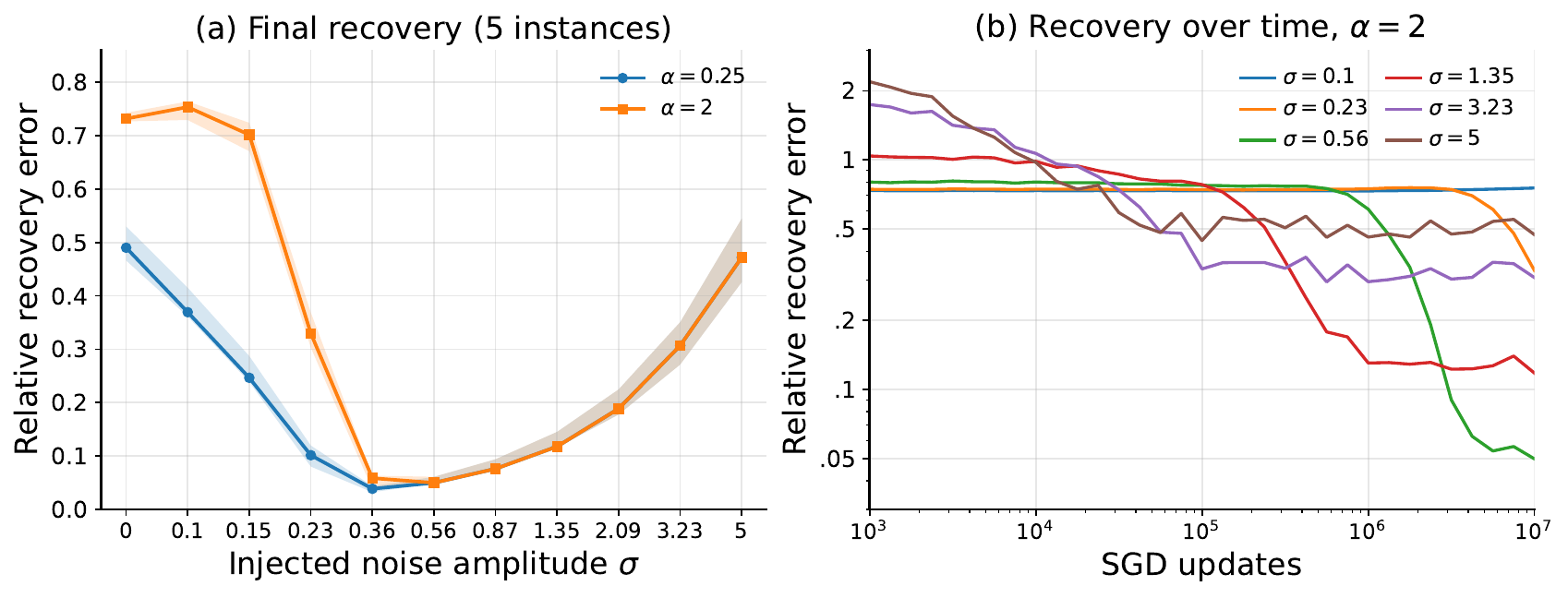}
    \caption{Effect of the injected label noise magnitude
    on recovery error.
    Left: median terminal recovery error as a function of
    $\sigma$, for $\alpha=0.25$ and $\alpha=2$, over five
    paired instances. Shaded regions indicate interquartile
    ranges. Positive noise magnitudes are displayed on a
    logarithmic scale, with $\sigma=0$ placed one grid
    interval to the left of $\sigma=0.1$.
    Right: median recovery error during training for
six selected positive noise magnitudes at $\alpha=2$.}
    \label{fig:sigma-sensitivity}
\end{figure}

\Cref{fig:sigma-sensitivity} shows that the noise magnitude
has a substantial effect on both the speed and accuracy
of recovery. For small noise magnitudes, recovery is slow,
especially at large initialization. At $\alpha=2$, the
median terminal error is $0.754$ for $\sigma=0.1$, close
to the error of ordinary SGD. Increasing the noise magnitude
to $\sigma\approx 0.239$ reduces the median error to $0.330$.
The smallest median error over the tested noise magnitudes
is $0.050$, attained at $\sigma\approx 0.569$.
At the smaller initialization $\alpha=0.25$, recovery is
faster, and the smallest median error is $0.039$, attained
at $\sigma\approx 0.368$.

However, increasing the noise magnitude further deteriorates
the final recovery accuracy. For both initialization scales,
the median terminal error increases to $0.076$ at
$\sigma\approx 0.879$, $0.189$ at $\sigma\approx 2.096$,
and $0.472$ at $\sigma=5$.

These observations are consistent with the two effects of
label noise. On the one hand, larger $\sigma$ accelerates
the slow regularization dynamics, whose time scale is
proportional to $\sigma^{-2}$, as predicted by
\Cref{prop:main-slow-flow}. On the other hand, at a fixed
step size, larger noise also produces larger fluctuations
and can limit the final recovery accuracy.

Overall, these experiments show that the improvement from
label noise SGD is robust to the initialization scale in
the tested setting, but that its finite-time performance
depends on the noise magnitude. Small noise may require
substantially more iterations to achieve recovery, while
large noise can prevent the algorithm from reaching a small
error at the chosen step size. The best noise magnitude
therefore depends on the step size and computational budget,
and the experiments do not establish a universal optimal
choice.

\subsection{Role of depth
for label noise SGD}
In this section, we focus
specifically
on the label noise SGD
results from~\Cref{fig:exp2-depth}.

\begin{figure}[H]
    \centering
    \includegraphics[width=\linewidth]{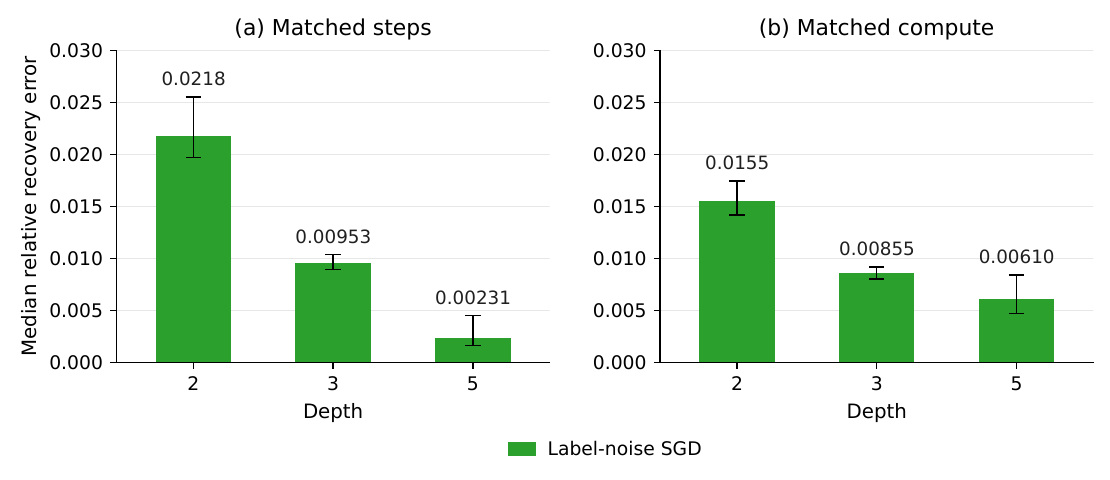}
    \caption{Effect of depth on label noise SGD.
    We show the label noise SGD results from \Cref{fig:exp2-depth}
    on a smaller vertical scale.
    Left: matched number of updates.
    Right: matched training compute.
    Bars show median final relative recovery errors over $512$
    instances, with $95\%$ bootstrap confidence intervals.}
    \label{fig:exp2-noise}
\end{figure} 

\Cref{fig:exp2-noise} shows that recovery with label noise SGD
improves with depth in both comparisons. From depth $2$ to depth
$5$, the median error decreases from $0.0218$ to $0.00231$ when
matching updates, an improvement by a factor of $9.4$.
When matching compute, it decreases from $0.0155$ to $0.00610$,
an improvement by a factor of $2.5$.
Thus, the advantage of depth persists when accounting for its
higher computational cost, although the improvement is smaller.

\section{Analysis of deterministic gradient descent and gradient flow}
\label{sec:clean}

In this section, we give our proofs of all of our results
that are specific to deterministic gradient descent and gradient flow.
In particular, we prove part (a) of~\Cref{thm:main},
while also characterizing the endpoint of gradient flow and thus
the starting point of sharpness flow.

\subsection{Notation and preliminary lemma for the deterministic analyses}
It is useful to work first at the level of the represented matrix.  Define
\begin{equation}
 \ell(M)=\frac1{2n}\norm{\mathcal A(M)-y}_2^2,
 \qquad
 \nabla\ell(M)=\frac1n\mathcal A^*(\mathcal A(M)-y).
 \label{eq:product-loss}
\end{equation}
Because $n\le d_1d_2$, the vectorized Gaussian sensing matrix has full row
rank almost surely.  On that probability-one event define
\begin{equation}
 \mu_{\mathcal A}^-=\lambda_{\min}\!\left(\frac{\mathcal A\mathcal A^*}{n}\right)>0,
 \qquad
 \mu_{\mathcal A}^+=\lambda_{\max}\!\left(\frac{\mathcal A\mathcal A^*}{n}\right).
 \label{eq:mu-L}
\end{equation}

To connect the initialization in \Cref{thm:main} with the scaled
notation used below, set
\begin{equation}
 \alpha:=\alpha_{\rm init},\qquad
 P_0:=\alpha^{-2}U_0U_0^{\mathsf T},\qquad
 Q_0:=\alpha^{-2}V_0V_0^{\mathsf T}.
 \label{eq:proof-normalized-grams}
\end{equation}
By the definition of $\alpha_{\rm init}$,
\begin{equation}
 P_0\succeq I_{d_1},\qquad Q_0\succeq I_{d_2},\qquad
 \min\{\lambda_{\min}(P_0),\lambda_{\min}(Q_0)\}=1.
 \label{eq:normalized-gram-lower}
\end{equation}
The initialization defines the positive-definite linear operator
\begin{equation}
 \mathcal G_0(N)=\frac12(P_0N+NQ_0).
 \label{eq:G0}
\end{equation}
We need only its lower spectral scale.  Write
\begin{equation}
 g_-:=\lambda_{\min}(\mathcal G_0)
 =\frac{\lambda_{\min}(P_0)+\lambda_{\min}(Q_0)}2\ge1.
 \label{eq:gminus}
\end{equation}
The eigenvalues of $\mathcal G_0$ are the half-sums of eigenvalues of
$P_0$ and $Q_0$, so the condition number in
\eqref{eq:init-condition-number} gives
$\norm{\mathcal G_0}_{\op}=\kappa_{\rm init}g_-$.  Hence, for every matrix $N$,
\begin{equation}
 g_-\norm N_{\F}^2
 \le \ip{N}{\mathcal G_0N}
 \le \kappa_{\rm init}g_-\norm N_{\F}^2,
 \label{eq:G0-spectral-bounds}
\end{equation}
and therefore
\begin{equation}
 g_-\mu_{\mathcal A}^- I_n
 \preceq \frac{\mathcal A\mathcal G_0\mathcal A^*}{n}
 \preceq \kappa_{\rm init}g_-\mu_{\mathcal A}^+I_n.
 \label{eq:G0-bounds}
\end{equation}
The exactly linearized dynamics start from the same initial product $M_0$ and
converge to the affine, initialization-weighted interpolator
\begin{equation}
 M_{\rm lin}
 =M_0+\mathcal G_0\mathcal A^*
   (\mathcal A\mathcal G_0\mathcal A^*)^{-1}
   \bigl(y-\mathcal A(M_0)\bigr).
 \label{eq:Mlin}
\end{equation}
The rest of this section shows that the deterministic dynamics remain close
to $M_{\rm lin}$ when $\alpha$ is large.  The high-probability estimates
needed to make ``large'' uniform over the sensing instance are deferred to the
end of the argument.

For this, the following lemma is useful.
Write
\[
 W=\begin{pmatrix}U\\V\end{pmatrix},
 \qquad \bar W=\frac{W}{\alpha},
 \qquad \bar W_0=\frac{W_0}{\alpha}.
\]
For the factor-size estimates below, set
\begin{equation}
 p_+:=\max\{\lambda_{\max}(P_0),\lambda_{\max}(Q_0)\}.
 \label{eq:pplus}
\end{equation}
Since $2\norm{\mathcal G_0}_{\op}
=\lambda_{\max}(P_0)+\lambda_{\max}(Q_0)$,
\begin{equation}
 p_+\le 2\kappa_{\rm init}g_-.
 \label{eq:pplus-bound}
\end{equation}
The initialization gives
\[
 \bar W_0\bar W_0^{\mathsf T}
 =
 \begin{pmatrix}
  P_0&\alpha^{-2}M_0\\
  \alpha^{-2}M_0^{\mathsf T}&Q_0
 \end{pmatrix}.
\]
Using \eqref{eq:normalized-gram-lower} and
\eqref{eq:pplus},
\begin{equation}
 \sigma_{\min}(\bar W_0)^2
 \ge 1-\frac{\norm{M_0}_{\op}}{\alpha^2},
 \qquad
 \norm{\bar W_0}_{\op}^2
 \le p_++\frac{\norm{M_0}_{\op}}{\alpha^2}.
 \label{eq:initial-stack-bounds}
\end{equation}

\begin{lemma}[What closeness to the initial factors implies]\label{lem:gram-close}
Suppose
\[
 \frac{\norm{M_0}_{\op}}{\alpha^2}\le\frac14,
 \qquad
 \norm{\bar W-\bar W_0}_{\op}\le q\le\frac12.
\]
Then $W$ has full row rank.  Moreover, if
\[
 P=\alpha^{-2}UU^{\mathsf T},\qquad Q=\alpha^{-2}VV^{\mathsf T},
\]
then
\begin{align}
 P&\succeq (\sqrt{\lambda_{\min}(P_0)}-q)^2I_{d_1},
 \label{eq:P-lower}\\
 Q&\succeq (\sqrt{\lambda_{\min}(Q_0)}-q)^2I_{d_2},
 \label{eq:Q-lower}\\
 \norm{P-P_0}_{\op}+\norm{Q-Q_0}_{\op}
 &\le 2q(2\sqrt{p_+}+q).
 \label{eq:PQ-close}
\end{align}
\end{lemma}

\begin{proof}
First, observe that \eqref{eq:initial-stack-bounds} and the hypotheses give
\[
 \sigma_{\min}(\bar W)
 \ge \sigma_{\min}(\bar W_0)-\norm{\bar W-\bar W_0}_{\op}
 \ge \frac{\sqrt3}{2}-\frac12>0.
\]
Thus $\bar W$, and therefore $W=\alpha\bar W$, has full row rank.

For the difference of row Gram matrices,
\begin{align*}
 P-P_0
 &=(U/\alpha-U_0/\alpha)(U/\alpha)^{\mathsf T}
   +(U_0/\alpha)(U/\alpha-U_0/\alpha)^{\mathsf T}.
\end{align*}
By \eqref{eq:pplus},
\[
 \norm{U_0/\alpha}_{\op}\le\sqrt{p_+},
 \qquad
 \norm{U/\alpha}_{\op}
 \le\sqrt{p_+}+q.
\]
Therefore
\[
 \norm{P-P_0}_{\op}
 \le q\bigl(2\sqrt{p_+}+q\bigr).
\]
The same estimate holds for $Q-Q_0$, proving \eqref{eq:PQ-close}.

Finally, the two block rows of $\bar W-\bar W_0$ have operator norm at most $q$.
Hence, for every $a\in\R^{d_1}$,
\begin{align*}
 \norm{(U/\alpha)^{\mathsf T}a}_2
 &\ge \norm{(U_0/\alpha)^{\mathsf T}a}_2
      -\norm{(U/\alpha-U_0/\alpha)^{\mathsf T}a}_2\\
 &\ge \sqrt{\lambda_{\min}(P_0)}\norm a_2-q\norm a_2.
\end{align*}
Squaring gives \eqref{eq:P-lower}; the proof of \eqref{eq:Q-lower} is
identical.
\end{proof}

\subsection{Convergence of gradient descent}

We now turn to the discrete deterministic algorithm from \Cref{thm:main}, whose factor step is $\eta$.  For the analysis in this subsection, set
\begin{equation}
 \gamma:=2\alpha^2\eta.
 \label{eq:gamma-clean-GD}
\end{equation}
Thus $\gamma$ is the effective matrix-level step, whereas $\eta$ remains the actual factor step used by the algorithm.  Let $\bar W_k=W_k/\alpha$ and $M_k=U_kV_k^{\mathsf T}$.  A single update gives
\begin{equation}
 \bar W_{k+1}
 =\left[
 I-\frac \gamma{2\alpha^2}
 \begin{pmatrix}
 0&\nabla\ell(M_k)\\
 \nabla\ell(M_k)^{\mathsf T}&0
 \end{pmatrix}
 \right]\bar W_k.
 \label{eq:Wbar-GD}
\end{equation}
Define
\[
 P_k=\alpha^{-2}U_kU_k^{\mathsf T},
 \qquad
 Q_k=\alpha^{-2}V_kV_k^{\mathsf T}.
\]
Expanding the product $U_{k+1}V_{k+1}^{\mathsf T}$ without dropping the quadratic term gives
\begin{equation}
 M_{k+1}=M_k-\gamma\mathcal G_0\nabla\ell(M_k)+E_k,
 \label{eq:GD-linear-plus-error}
\end{equation}
where
\begin{align}
 E_k={}&-\frac \gamma2\Bigl((P_k-P_0)\nabla\ell(M_k)
 +\nabla\ell(M_k)(Q_k-Q_0)\Bigr)\notag\\
 &+\frac{\gamma^2}{4\alpha^2}
 \nabla\ell(M_k)(V_k/\alpha)(U_k/\alpha)^{\mathsf T}\nabla\ell(M_k).
 \label{eq:GD-E}
\end{align}
Define
\begin{equation}
 q_\alpha
 =\frac{2(\sqrt{2p_+}+1/2)}
        {\alpha^2g_-\mu_{\mathcal A}^-}
 \sqrt{\frac{\mu_{\mathcal A}^+}{n}}
 \norm{\mathcal A(M_0)-y}_2.
 \label{eq:qalpha}
\end{equation}
\begin{proposition}[The actual deterministic iterates stay close to the linearized iteration]\label{prop:clean-GD}
Assume
\begin{equation}
 0<\gamma\le(\kappa_{\rm init}g_-\mu_{\mathcal A}^+)^{-1},
 \qquad
 \frac{\norm{M_0}_{\op}}{\alpha^2}\le\frac14,
 \qquad
 q_\alpha\le\frac14,
 \label{eq:GD-cond1}
\end{equation}
and
\begin{equation}
 q_\alpha\bigl(2\sqrt{p_+}+q_\alpha\bigr)
 +\frac{\gamma\left(\sqrt{p_+}+\frac12\right)^2}{4\alpha^2}
  \sqrt{\frac{\mu_{\mathcal A}^+}n}\,\norm{\mathcal A(M_0)-y}_2
 \le\frac{g_-\mu_{\mathcal A}^-}{2\mu_{\mathcal A}^+}.
 \label{eq:GD-cond2}
\end{equation}
Then
\begin{align}
 \norm{\mathcal A(M_k)-y}_2
 &\le\left(1-\frac{\gamma g_-\mu_{\mathcal A}^-}{2}\right)^k
       \norm{\mathcal A(M_0)-y}_2,
 \label{eq:GD-residual}\\
 \sup_{k\ge0}\norm{\bar W_k-\bar W_0}_{\op}
 &\le q_\alpha.
 \label{eq:GD-Wbar}
\end{align}
The factors converge to an exact-fit endpoint with full-row-rank stack.  Denote its product by $\widehat M_{\rm GD}(\alpha,\eta)$.  Then
\begin{equation}
 \begin{aligned}
 \norm{\widehat M_{\rm GD}(\alpha,\eta)-M_{\rm lin}}_{\F}
 \le{}&\frac{2\sqrt{\kappa_{\rm init}}}{g_-\mu_{\mathcal A}^-}
 \sqrt{\frac{\mu_{\mathcal A}^+}n}\,\norm{\mathcal A(M_0)-y}_2\\
 &\times\Biggl[
 q_\alpha\bigl(2\sqrt{p_+}+q_\alpha\bigr)\\
 &\qquad
 +\frac{\gamma\left(\sqrt{p_+}+\frac12\right)^2}{4\alpha^2}
  \sqrt{\frac{\mu_{\mathcal A}^+}n}\,\norm{\mathcal A(M_0)-y}_2
 \Biggr].
 \end{aligned}
 \label{eq:GD-endpoint-bound}
\end{equation}
\end{proposition}

\begin{proof}
Set $r_k=\mathcal A(M_k)-y$.  We prove simultaneously, by induction on $k$, the two bounds in \eqref{eq:GD-residual}--\eqref{eq:GD-Wbar}.

At $k=0$, $r_0=\mathcal A(M_0)-y$ and $\bar W_0-\bar W_0=0$, so both statements are true.  Assume they hold through index $k$.

\medskip
\noindent\textbf{Step 1: bound the error in the product iteration.}
For every $j\le k$, the two block rows satisfy
\[
 \norm{U_j/\alpha}_{\op},\norm{V_j/\alpha}_{\op}
 \le\sqrt{p_+}+q_\alpha
 \le\sqrt{p_+}+\frac12.
\]
By \Cref{lem:gram-close},
\[
 \frac12\bigl(\norm{P_j-P_0}_{\op}+\norm{Q_j-Q_0}_{\op}\bigr)
 \le q_\alpha\bigl(2\sqrt{p_+}+q_\alpha\bigr).
\]
Also
\begin{align*}
 \norm{\nabla\ell(M_j)}_{\F}
 &=\frac1n\norm{\mathcal A^*r_j}_{\F}\\
 &\le\sqrt{\frac{\mu_{\mathcal A}^+}n}\norm{r_j}_2\\
 &\le\sqrt{\frac{\mu_{\mathcal A}^+}n}\,\norm{\mathcal A(M_0)-y}_2
 \left(1-\frac{\gamma g_-\mu_{\mathcal A}^-}{2}\right)^j.
\end{align*}
The first line of \eqref{eq:GD-E} is therefore at most
\[
 \gamma q_\alpha\bigl(2\sqrt{p_+}+q_\alpha\bigr)\norm{\nabla\ell(M_j)}_{\F}.
\]
For the quadratic line, use
\[
 \norm{U_j/\alpha}_{\op},\norm{V_j/\alpha}_{\op}
 \le\sqrt{p_+}+\frac12
\]
and
\[
 \norm{\nabla\ell(M_j)}_{\op}
 \le\norm{\nabla\ell(M_j)}_{\F}
 \le\sqrt{\frac{\mu_{\mathcal A}^+}n}\,\norm{\mathcal A(M_0)-y}_2.
\]
Then
\begin{align*}
 &\frac{\gamma^2}{4\alpha^2}
 \norm{\nabla\ell(M_j)(V_j/\alpha)(U_j/\alpha)^{\mathsf T}\nabla\ell(M_j)}_{\F}\le
 \gamma\frac{\gamma\left(\sqrt{p_+}+\frac12\right)^2}{4\alpha^2}
 \sqrt{\frac{\mu_{\mathcal A}^+}n}\,\norm{\mathcal A(M_0)-y}_2\,
 \norm{\nabla\ell(M_j)}_{\F}.
\end{align*}
Consequently
\begin{equation}
 \begin{aligned}
 \norm{E_j}_{\F}
 \le{}&\gamma\Biggl[
 q_\alpha\bigl(2\sqrt{p_+}+q_\alpha\bigr)+
 \frac{\gamma\left(\sqrt{p_+}+\frac12\right)^2}{4\alpha^2}
 \sqrt{\frac{\mu_{\mathcal A}^+}n}\,\norm{\mathcal A(M_0)-y}_2
 \Biggr]
 \norm{\nabla\ell(M_j)}_{\F}.
 \end{aligned}
 \label{eq:GD-E-bound}
\end{equation}

\medskip
\noindent\textbf{Step 2: the residual contracts.}
Applying $\mathcal A$ to \eqref{eq:GD-linear-plus-error},
\[
 r_{k+1}
 =\left(I_n-\frac \gamma n\mathcal A\mathcal G_0\mathcal A^*\right)r_k
 +\mathcal A(E_k).
\]
The eigenvalues of $\mathcal A\mathcal G_0\mathcal A^*/n$ lie in
$[g_-\mu_{\mathcal A}^-,\kappa_{\rm init}g_-\mu_{\mathcal A}^+]$.  Since $\gamma\le(\kappa_{\rm init}g_-\mu_{\mathcal A}^+)^{-1}$,
\[
 \left\|I_n-\frac \gamma n\mathcal A\mathcal G_0\mathcal A^*\right\|_{\op}
 \le1-\gamma g_-\mu_{\mathcal A}^-.
\]
Furthermore
\[
 \norm{\mathcal A(E_k)}_2
 \le\sqrt{n\mu_{\mathcal A}^+}\norm{E_k}_{\F}.
\]
Combining this with \eqref{eq:GD-E-bound} and
$\norm{\nabla\ell(M_k)}_{\F}\le\sqrt{\mu_{\mathcal A}^+/n}\norm{r_k}_2$ gives
\begin{align*}
 \norm{\mathcal A(E_k)}_2
 \le{}&\gamma\mu_{\mathcal A}^+\Biggl[
 q_\alpha\bigl(2\sqrt{p_+}+q_\alpha\bigr)+
 \frac{\gamma\left(\sqrt{p_+}+\frac12\right)^2}{4\alpha^2}
 \sqrt{\frac{\mu_{\mathcal A}^+}n}\,\norm{\mathcal A(M_0)-y}_2
 \Biggr]\norm{r_k}_2.
\end{align*}
By \eqref{eq:GD-cond2}, the bracket multiplied by $\mu_{\mathcal A}^+$ is at most $g_-\mu_{\mathcal A}^-/2$.  Hence
\[
 \norm{r_{k+1}}_2
 \le\left(1-\gamma g_-\mu_{\mathcal A}^-+\frac{\gamma g_-\mu_{\mathcal A}^-}{2}\right)\norm{r_k}_2
 =\left(1-\frac{\gamma g_-\mu_{\mathcal A}^-}{2}\right)\norm{r_k}_2.
\]
This proves the residual induction step. Summing the resulting geometric series gives a bound that will be used twice:
\begin{align}
 \sum_{j=0}^\infty \gamma\norm{\nabla\ell(M_j)}_{\F}
 &\le \gamma\sqrt{\frac{\mu_{\mathcal A}^+}n}\,\norm{\mathcal A(M_0)-y}_2
   \sum_{j=0}^\infty\left(1-\frac{\gamma g_-\mu_{\mathcal A}^-}{2}\right)^j\notag\\
 &=\frac2{g_-\mu_{\mathcal A}^-}\sqrt{\frac{\mu_{\mathcal A}^+}n}\,\norm{\mathcal A(M_0)-y}_2.
 \label{eq:GD-grad-sum}
\end{align}

\medskip
\noindent\textbf{Step 3: the factors cannot drift far.}
From \eqref{eq:Wbar-GD},
\begin{align*}
 \norm{\bar W_{k+1}-\bar W_0}_{\op}
 &\le\sum_{j=0}^k\norm{\bar W_{j+1}-\bar W_j}_{\op}\\
 &\le\frac{
       \sqrt{2p_+}+\frac12}{2\alpha^2}
       \sum_{j=0}^k\gamma\norm{\nabla\ell(M_j)}_{\F}\\
 &\le\frac{
       \sqrt{2p_+}+\frac12}
          {\alpha^2g_-\mu_{\mathcal A}^-}
       \sqrt{\frac{\mu_{\mathcal A}^+}n}\,
       \norm{\mathcal A(M_0)-y}_2\\
 &=\frac12q_\alpha\le q_\alpha.
\end{align*}
This closes the induction.

\medskip
\noindent\textbf{Step 4: convergence and exact fitting.}
Equation \eqref{eq:GD-grad-sum} and the update \eqref{eq:Wbar-GD} imply
\[
 \sum_{j=0}^\infty\norm{\bar W_{j+1}-\bar W_j}_{\op}<\infty.
\]
Thus $\bar W_k$ converges, and so do $U_k$ and $V_k$.  The residual bound tends to zero, so the limiting product is an exact fit.  Moreover, \eqref{eq:GD-cond1}, \eqref{eq:GD-Wbar}, and
\Cref{lem:gram-close} imply that the endpoint stack has full row rank.

\medskip
\noindent\textbf{Step 5: comparison with the linearized discrete iteration.}
Let
\[
 \overline M_{k+1}=\overline M_k-\gamma\mathcal G_0\nabla\ell(\overline M_k),
 \qquad \overline M_0=M_0.
\]
Its residual is multiplied by
$I_n-\gamma\mathcal A\mathcal G_0\mathcal A^*/n$, whose eigenvalues lie in
$[0,1-\gamma g_-\mu_{\mathcal A}^-]$.  Hence the residual converges to zero.
Every $\overline M_k-M_0$ belongs to the range of
$\mathcal G_0\mathcal A^*$, so, exactly as in the flow argument,
$\overline M_k\to M_{\rm lin}$.

In the $\mathcal G_0^{-1}$ norm, the linear update
$I-\gamma\mathcal G_0\mathcal A^*\mathcal A/n$ is nonexpansive.  To see this directly, conjugate by $\mathcal G_0^{1/2}$: it becomes
\[
 I-\frac \gamma n\mathcal G_0^{1/2}\mathcal A^*\mathcal A\mathcal G_0^{1/2},
\]
a symmetric matrix whose eigenvalues lie in $[0,1]$ because
$\gamma\le(\kappa_{\rm init}g_-\mu_{\mathcal A}^+)^{-1}$.  Iterating the difference equation from \eqref{eq:GD-linear-plus-error} therefore gives
\[
 \norm{M_k-\overline M_k}_{\F}
 \le\sqrt{\kappa_{\rm init}}\sum_{j=0}^{k-1}\norm{E_j}_{\F}.
\]
Use \eqref{eq:GD-E-bound} and then \eqref{eq:GD-grad-sum}.  The resulting bound is uniform in $k$, and passing to the limit gives exactly \eqref{eq:GD-endpoint-bound}.
\end{proof}

\subsection{The linearized interpolator does not achieve recovery}

In this section, we show that the linear interpolator does not
achieve meaningfully more recovery than the initialization, with high probability.

\begin{proposition}[Lower bound for the linearized interpolator]\label{prop:Mlin-bad}
For every fixed initialization $(U_0,V_0)$, chosen independently of the sensing
matrices, and every $1\le n<d_1d_2$, with probability at least
\begin{equation}
 1-2e^{-c(d_1d_2-n)}-e^{-cd_1d_2},
 \label{eq:rowspace-prob}
\end{equation}
one has
\begin{equation}
 \norm{M_{\rm lin}-M_\star}_{\F}
 \ge
 \sqrt{\frac{d_1d_2-n}{4d_1d_2}}\,
 \frac{\norm{M_\star-M_0}_{\F}}{\kappa_{\rm init}}.
 \label{eq:Mlin-lower}
\end{equation}
In particular, if $n\le d_1d_2/2$,
\begin{equation}
 \norm{M_{\rm lin}-M_\star}_{\F}
 \ge\frac1{\sqrt8\,\kappa_{\rm init}}
       \norm{M_\star-M_0}_{\F}.
 \label{eq:Mlin-half}
\end{equation}
\end{proposition}

\begin{proof}
If $M_0=M_\star$, both displayed lower bounds are zero and there is nothing
to prove.  Assume therefore that $M_0\ne M_\star$.

By \eqref{eq:Mlin},
$M_{\rm lin}-M_0$ belongs to the subspace $\mathcal G_0\mathsf S$.  Hence
\begin{align}
 \norm{M_{\rm lin}-M_\star}_{\F}
 &\ge\dist(M_\star-M_0,\mathcal G_0\mathsf S)\\
 &=\inf_{Y\in\mathsf S}
    \norm{\mathcal G_0\bigl(
       \mathcal G_0^{-1}(M_\star-M_0)-Y\bigr)}_{\F}\\
 &\ge\lambda_{\min}(\mathcal G_0)
    \dist(\mathcal G_0^{-1}(M_\star-M_0),\mathsf S).
 \label{eq:dist-transform}
\end{align}
The matrix $\mathcal G_0^{-1}(M_\star-M_0)$ is fixed before the Gaussian row
space is drawn.  Rotational invariance therefore implies
\[
 \frac{\norm{P_{\mathsf S^\perp}
       \mathcal G_0^{-1}(M_\star-M_0)}_{\F}^2}
      {\norm{\mathcal G_0^{-1}(M_\star-M_0)}_{\F}^2}
 \stackrel{d}=\frac{X_1}{X_1+X_2},
\]
where $X_1\sim\chi^2_{d_1d_2-n}$ and $X_2\sim\chi^2_n$ are independent.
Standard chi-square concentration gives, outside an event of probability at
most $2e^{-c(d_1d_2-n)}+e^{-cd_1d_2}$,
\[
 X_1\ge\frac{d_1d_2-n}{2},
 \qquad
 X_1+X_2\le2d_1d_2.
\]
Thus
\begin{align*}
 \dist(\mathcal G_0^{-1}(M_\star-M_0),\mathsf S)
 &\ge\sqrt{\frac{d_1d_2-n}{4d_1d_2}}
       \norm{\mathcal G_0^{-1}(M_\star-M_0)}_{\F}\\
 &\ge\sqrt{\frac{d_1d_2-n}{4d_1d_2}}
       \frac{\norm{M_\star-M_0}_{\F}}
            {\norm{\mathcal G_0}_{\op}}.
\end{align*}
Combining this with \eqref{eq:dist-transform} gives
\[
 \norm{M_{\rm lin}-M_\star}_{\F}
 \ge\sqrt{\frac{d_1d_2-n}{4d_1d_2}}
 \frac{\lambda_{\min}(\mathcal G_0)}{\norm{\mathcal G_0}_{\op}}
 \norm{M_\star-M_0}_{\F}.
\]
The ratio is $1/\kappa_{\rm init}$ by
\eqref{eq:init-condition-number}, proving \eqref{eq:Mlin-lower}.  If
$n\le d_1d_2/2$, then
$(d_1d_2-n)/(4d_1d_2)\ge1/8$, which gives \eqref{eq:Mlin-half}.
\end{proof}

\subsection{Conclusion of the deterministic part of~\Cref{thm:main}}
\label{subsec:clean-conclusion}

To finish the argument, we require the following control on the loss
at initialization.

\begin{lemma}[Gaussian conditioning for the deterministic branch]
\label{lem:clean-gaussian-conditioning}
Assume $n\le d_1d_2/2$.  There are numerical constants $c,C>0$ such that,
for every fixed $M_0,M_\star$, with probability at least $1-Ce^{-cn}$,
\begin{equation}
 c\,\frac{d_1d_2}{n}
 \le \mu_{\mathcal A}^-
 \le \mu_{\mathcal A}^+
 \le C\,\frac{d_1d_2}{n},
 \label{eq:clean-mu-event}
\end{equation}
and
\begin{equation}
 \frac1{\mu_{\mathcal A}^-}
 \sqrt{\frac{\mu_{\mathcal A}^+}{n}}\,
 \norm{\mathcal A(M_0)-y}_2
 \le
 C\sqrt{\frac{n}{d_1d_2}}\,
 \norm{M_\star-M_0}_{\F}.
 \label{eq:clean-residual-event}
\end{equation}
The event depends only on the sensing matrices and the fixed displacement
$M_\star-M_0$, not on the initialization scale.
\end{lemma}

\begin{proof}
After vectorization, write the sensing map as an $n\times(d_1d_2)$ standard
Gaussian matrix $G$.  Since $n\le d_1d_2/2$, the Gaussian singular-value
bound in \Cref{prop:external-gaussian-sv}, applied with
$t=(\sqrt{d_1d_2}-\sqrt n)/2$, gives
\[
 c\sqrt{d_1d_2}\le \sigma_{\min}(G)
 \le \sigma_{\max}(G)\le C\sqrt{d_1d_2}
\]
outside an event of probability at most $Ce^{-c d_1d_2}$.  Dividing the
squared singular values by $n$ proves \eqref{eq:clean-mu-event}.

Let $H=M_0-M_\star$.  If $H=0$, then
$\mathcal A(M_0)-y=0$ and \eqref{eq:clean-residual-event} is immediate.
Otherwise, $G\operatorname{vec}(H)/\norm H_{\F}$ is a standard Gaussian
vector in $\R^n$, so standard chi-square concentration gives
\[
 \norm{\mathcal A(H)}_2\le C\sqrt n\,\norm H_{\F}
\]
outside an event of probability at most $Ce^{-cn}$.  Combining this with
\eqref{eq:clean-mu-event} and $y=\mathcal A(M_\star)$ proves
\eqref{eq:clean-residual-event}.  Since $d_1d_2\ge2n$, the total failure
probability is $Ce^{-cn}$ after changing the numerical constants.
\end{proof}

Fix now a sensing instance for which $\mathcal A$ has full row rank and both
\Cref{prop:Mlin-bad,lem:clean-gaussian-conditioning} hold.  Define the
factor-step threshold
\begin{equation}
 \eta_{\rm GD}(\alpha)
 :=\frac{1}{2\alpha^2\kappa_{\rm init}g_-\mu_{\mathcal A}^+}.
 \label{eq:clean-stepsize-threshold}
\end{equation}
We show that, uniformly on the Gaussian conditioning event, all hypotheses of
\Cref{prop:clean-GD} hold once $\alpha$ is sufficiently large.
Put $\Delta_0:=\norm{M_\star-M_0}_{\F}$.  By
\Cref{lem:clean-gaussian-conditioning},
\begin{equation}
 \frac{\mu_{\mathcal A}^-}{\mu_{\mathcal A}^+}\ge c,
 \qquad
 \frac1{\mu_{\mathcal A}^-}
 \sqrt{\frac{\mu_{\mathcal A}^+}{n}}\,
 \norm{\mathcal A(M_0)-y}_2
 \le C\sqrt{\frac{n}{d_1d_2}}\,\Delta_0.
 \label{eq:large-init-conditioning}
\end{equation}
Using $p_+\le2\kappa_{\rm init}g_-$ in the definition of $q_\alpha$ gives
\begin{equation}
 q_\alpha
 \le
 \frac{C\sqrt{\kappa_{\rm init}}}{\alpha^2\sqrt{g_-}}
 \sqrt{\frac{n}{d_1d_2}}\,\Delta_0
 \le
 \frac{C\sqrt{\kappa_{\rm init}}}{\alpha^2}
 \sqrt{\frac{n}{d_1d_2}}\,\Delta_0.
 \label{eq:qalpha-kappa-only}
\end{equation}
In particular, $q_\alpha\le1/4$ for all sufficiently large $\alpha$.
Moreover, since $p_+\ge1$,
\begin{equation}
 q_\alpha\bigl(2\sqrt{p_+}+q_\alpha\bigr)
 \le
 \frac{C\kappa_{\rm init}}{\alpha^2}
 \sqrt{\frac{n}{d_1d_2}}\,\Delta_0,
 \label{eq:gram-perturbation-uniform}
\end{equation}
where the factor $\sqrt{g_-}$ from $\sqrt{p_+}$ cancels the
$g_-^{-1/2}$ in the first bound in \eqref{eq:qalpha-kappa-only}.

Now let $0<\eta\le\eta_{\rm GD}(\alpha)$ and set
$\gamma=2\alpha^2\eta$.  Then
$\gamma\le(\kappa_{\rm init}g_-\mu_{\mathcal A}^+)^{-1}$.  The second term
in the perturbation bracket in \eqref{eq:GD-cond2} satisfies
\begin{align}
 &\frac{\gamma\left(\sqrt{p_+}+\frac12\right)^2}{4\alpha^2}
 \sqrt{\frac{\mu_{\mathcal A}^+}{n}}\,
 \norm{\mathcal A(M_0)-y}_2\notag\\
 &\qquad\le
 \frac{C}{\alpha^2\mu_{\mathcal A}^+}
 \sqrt{\frac{\mu_{\mathcal A}^+}{n}}\,
 \norm{\mathcal A(M_0)-y}_2
 \le
 \frac{C}{\alpha^2}
 \sqrt{\frac{n}{d_1d_2}}\,\Delta_0.
 \label{eq:discrete-perturbation-uniform}
\end{align}
Here we used $(\sqrt{p_+}+1/2)^2\le C\kappa_{\rm init}g_-$ and
$\mu_{\mathcal A}^-\le\mu_{\mathcal A}^+$ in the last step.  Combining
\eqref{eq:gram-perturbation-uniform} and
\eqref{eq:discrete-perturbation-uniform}, the entire bracket in
\eqref{eq:GD-cond2} is at most
\begin{equation}
 \frac{C\kappa_{\rm init}}{\alpha^2}
 \sqrt{\frac{n}{d_1d_2}}\,\Delta_0,
 \label{eq:GD-bracket-uniform}
\end{equation}
uniformly for $0<\eta\le\eta_{\rm GD}(\alpha)$.

Because $g_-\ge1$ and
$\mu_{\mathcal A}^-/\mu_{\mathcal A}^+\ge c$, the bounds above show that,
for all sufficiently large $\alpha$,
\[
 \frac{\norm{M_0}_{\op}}{\alpha^2}\le\frac14,
 \qquad q_\alpha\le\frac14,
\]
and \eqref{eq:GD-cond2} holds for every
$0<\eta\le\eta_{\rm GD}(\alpha)$.  Thus
\Cref{prop:clean-GD} both apply, and deterministic GD converges
to an exact fit.  In addition, \eqref{eq:GD-endpoint-bound},
\eqref{eq:large-init-conditioning}, and \eqref{eq:GD-bracket-uniform} give
\begin{equation}
 \norm{\widehat M_{\rm GD}(\alpha,\eta)-M_{\rm lin}}_{\F}
 \le
 \frac{C\kappa_{\rm init}^{3/2}}{\alpha^2}
 \frac{n}{d_1d_2}\,\Delta_0^2,
 \label{eq:GD-endpoint-uniform}
\end{equation}
uniformly over the same step-size interval.  If $\Delta_0>0$, enlarge the
initialization threshold so that the right side is at most
\begin{equation}
 \frac1{2\sqrt8\,\kappa_{\rm init}}\Delta_0.
 \label{eq:GD-endpoint-choice}
\end{equation}
If $\Delta_0=0$, this endpoint error is already zero.

Finally, if $M_0=M_\star$, the lower bound in
\Cref{thm:main} is zero.  Otherwise, the reverse triangle inequality,
\eqref{eq:Mlin-half}, and \eqref{eq:GD-endpoint-choice} give
\begin{align*}
 \norm{\widehat M_{\rm GD}(\alpha,\eta)-M_\star}_{\F}
 &\ge\norm{M_{\rm lin}-M_\star}_{\F}
      -\norm{\widehat M_{\rm GD}(\alpha,\eta)-M_{\rm lin}}_{\F}\\
 &\ge\frac1{\sqrt8\,\kappa_{\rm init}}\Delta_0
      -\frac1{2\sqrt8\,\kappa_{\rm init}}\Delta_0\\
 &=\frac1{4\sqrt2\,\kappa_{\rm init}}\Delta_0.
\end{align*}
This is part~(a) of \Cref{thm:main}.

All bounds used to choose the initialization threshold depend only on
$\kappa_{\rm init}$ and the fixed problem parameters, not on the realized
sensing matrices.  This is the meaning of ``$\alpha_{\rm init}$ sufficiently
large'' in \Cref{thm:main}.  The cancellations in
\eqref{eq:gram-perturbation-uniform} and \eqref{eq:GD-endpoint-uniform} are
what remove any separate dependence on the absolute size of the normalized
row Grams.

\subsection{Constructing large initializations}
\label{subsec:init-realizability}

We now check that the hypotheses on $\alpha_{\rm init}$ and $\kappa_{\rm init}$ of part (a) of \Cref{thm:main} do not
place any restrictions on the initial product $M_0$. 

\begin{lemma}[Existence of arbitrarily large initializations]
\label{lem:large-initialization-construction}
Let $M_0\in\R^{d_1\times d_2}$ and $m\ge d_1+d_2$.  For every $a>0$ there
exist matrices $U_0\in\R^{d_1\times m}$ and $V_0\in\R^{d_2\times m}$
whose stack $W_0=\binom{U_0}{V_0}$ has full row rank and such that
\[
 U_0V_0^{\trans}=M_0,
 \qquad
 \alpha_{\rm init}=a.
\]
For the normalization \eqref{eq:proof-normalized-grams},
\begin{equation}
 P_0=I_{d_1},
 \qquad
 Q_0=I_{d_2}+a^{-4}M_0^{\trans}M_0,
 \label{eq:explicit-large-init-grams}
\end{equation}
and in particular
\begin{equation}
 \kappa_{\rm init}
 \le 1+\frac{\norm{M_0}_{\op}^2}{2a^4}.
 \label{eq:explicit-large-init-shape}
\end{equation}
Hence $\kappa_{\rm init}\to1$ as $a\to\infty$.
\end{lemma}

\begin{proof}
Take
\[
 U_0=\begin{bmatrix}aI_{d_1}&0&0\end{bmatrix},
 \qquad
 V_0=\begin{bmatrix}a^{-1}M_0^{\trans}&aI_{d_2}&0\end{bmatrix},
\]
where the final zero blocks are omitted when $m=d_1+d_2$.  Then
$U_0V_0^{\trans}=M_0$ and
\[
 U_0U_0^{\trans}=a^2I_{d_1},
 \qquad
 V_0V_0^{\trans}=a^2I_{d_2}+a^{-2}M_0^{\trans}M_0\succeq a^2I_{d_2}.
\]
The identity blocks in disjoint column sets also show that
$\binom{U_0}{V_0}$ has full row rank.  Thus $\alpha_{\rm init}=a$, and
division by $a^2$ gives \eqref{eq:explicit-large-init-grams}.  Finally,
\[
 \kappa_{\rm init}
 =\frac{\lambda_{\max}(P_0)+\lambda_{\max}(Q_0)}
        {\lambda_{\min}(P_0)+\lambda_{\min}(Q_0)}
 \le \frac{2+a^{-4}\norm{M_0}_{\op}^2}{2},
\]
which is \eqref{eq:explicit-large-init-shape}.
\end{proof}

For the asymptotic discussion in \Cref{sec:mechanism-separation}, it is also
useful to know that the normalized row Grams can be held fixed while the
scale grows.

\begin{lemma}[Realizability at fixed normalized row Grams]
\label{lem:fixed-gram-realizability}
Let $P_0\succ0$, $Q_0\succ0$, and $M_0\in\R^{d_1\times d_2}$, with
\[
 \min\{\lambda_{\min}(P_0),\lambda_{\min}(Q_0)\}=1.
\]
If $m\ge d_1+d_2$, then for every $\alpha>0$ such that
\begin{equation}
 \alpha^4>
 \norm{P_0^{-1/2}M_0Q_0^{-1/2}}_{\op}^2,
 \label{eq:fixed-gram-realizability-cond}
\end{equation}
there exist full-row-rank factors $U_0,V_0$ satisfying
\begin{equation}
 U_0V_0^{\trans}=M_0,\qquad
 U_0U_0^{\trans}=\alpha^2P_0,\qquad
 V_0V_0^{\trans}=\alpha^2Q_0.
 \label{eq:fixed-gram-realizability}
\end{equation}
For these factors, $\alpha_{\rm init}=\alpha$.
\end{lemma}

\begin{proof}
Consider
\[
 K_\alpha=
 \begin{pmatrix}
  \alpha^2P_0&M_0\\
  M_0^{\trans}&\alpha^2Q_0
 \end{pmatrix}.
\]
Its lower-right block is positive definite, and its Schur complement is
\[
 \alpha^2P_0-\alpha^{-2}M_0Q_0^{-1}M_0^{\trans}.
\]
Condition \eqref{eq:fixed-gram-realizability-cond} makes this Schur
complement positive definite, hence $K_\alpha\succ0$.  Factor
$K_\alpha=RR^{\trans}$, pad $R$ with zero columns if $m>d_1+d_2$, and
partition its rows as $R=\binom{U_0}{V_0}$.  The identities in
\eqref{eq:fixed-gram-realizability} follow from $RR^{\trans}=K_\alpha$.
Moreover,
\[
 \min\{\sigma_{\min}(U_0)^2,\sigma_{\min}(V_0)^2\}
 =\alpha^2
 \min\{\lambda_{\min}(P_0),\lambda_{\min}(Q_0)\}
 =\alpha^2,
\]
so $\alpha_{\rm init}=\alpha$.
\end{proof}

The first lemma shows that the large-initialization regime in the theorem is
non-vacuous for every fixed $M_0$.  The second justifies the fixed-Gram,
large-$\alpha$ family used only to state the asymptotic interpretation in
\Cref{prop:main-clean-linearized}.  We now turn to the noisy branch.

\subsection{Proof of the one-layer neural network lower bound}\label{app:single-layer-SGD}

\begin{proposition}\label{prop:single_layer_label_noise_SGD}
Consider the setting of \Cref{thm:main}, and consider label noise SGD applied directly to $M$,
\[
 M_{k+1}
 =M_k-\eta\nabla\ell_{i_k,\xi_k}(M_k),
 \qquad
 \ell_{i,\xi}(M)
 =\frac12\bigl(\ip{A_i}{M}-y_i-\xi\bigr)^2,
\]
where $i_k$ is sampled uniformly from $\{1,\ldots,n\}$ and
$\xi_k\in\{-\sigma,+\sigma\}$.
There exist numerical constants $c,C>0$
such that, with probability at least $1-Ce^{-cn}$ over the sensing matrices,
for any step-size $\eta$,
\[
 \norm{M_k-M_\star}_{\F}
 \ge \frac1{\sqrt 8}\norm{M_0-M_\star}_{\F}
 \qquad\text{for all }k\ge0.
\]
\end{proposition}
\begin{proof}
Let
\[
 \mathsf S=\operatorname{span}\{A_1,\ldots,A_n\}.
\]
Since
\[
 \nabla\ell_{i,\xi}(M)
 =\bigl(\ip{A_i}{M}-y_i-\xi\bigr)A_i\in\mathsf S,
\]
every update lies in $\mathsf S$. Hence, pathwise for every $k$,
\[
 P_{\mathsf S^\perp}(M_k-M_\star)
 =P_{\mathsf S^\perp}(M_0-M_\star),
\] where $P_{\mathsf S^{\perp}}$ denotes the orthogonal projection
onto $S^{\perp}$. Therefore
\begin{equation}
 \norm{M_k-M_\star}_{\F}
 \ge
 \norm{P_{\mathsf S^\perp}(M_0-M_\star)}_{\F}.
 \label{eq:single-layer-invariant}
\end{equation}

Set $D=d_1d_2$ and $H=M_0-M_\star$. If $H=0$, the claim is immediate.
Otherwise, $\mathsf S$ is a uniformly random
$n$-dimensional subspace of $\R^D$ and
\[
 \frac{\norm{P_{\mathsf S^\perp}H}_{\F}^2}{\norm{H}_{\F}^2}
 \stackrel{d}{=}\frac{X_1}{X_1+X_2},
 \qquad
 X_1\sim\chi^2_{D-n},\quad X_2\sim\chi^2_n,
\]
with $X_1$ and $X_2$ independent. Standard chi-square concentration implies,
with probability at least $1-2e^{-c(D-n)}-e^{-cn}\geqslant
1 - Ce^{-cn}$, we have
\[
 X_1\ge\frac{D-n}{2},
 \qquad
 X_1+X_2\le2D.
\]
Since $n\le D/2$,
\[
 \norm{P_{\mathsf S^\perp}H}_{\F}
 \ge
 \sqrt{\frac{D-n}{4D}}\norm{H}_{\F}
 \ge\frac1{\sqrt8}\norm{H}_{\F}.
\]
\end{proof}

\section{Analysis of the sharpness flow}
\label{sec:sharpness-flow}

In this section, we assume that we have
a sensing instance for which
\begin{enumerate}[label=(\roman*)]
 \item $\mathcal A$ has full row rank;
 \item $S_L,S_R\succ0$;
 \item $M_\star$ is the unique minimizer of \eqref{eq:weighted-program}; and
 \item the generic transversality property proved below holds.
\end{enumerate}
As we will verify, all four properties hold on the high-probability event assembled in the final section.

The sharpness flow starts from a feasible endpoint of deterministic gradient flow whose stacked factor state has full row rank.  For the common initialization in \Cref{thm:main}, existence of such an endpoint follows from \Cref{prop:full-stack-clean-GF} without any large-initialization assumption.  The purpose of this section is to prove that the constrained negative-gradient flow of $J$ from that point exists for all time and that its product converges to $M_\star$.

\subsection{Preliminary results on the sharpness}
\label{subsec:sharpness_preliminary}

In this section, we give some
useful preliminary results on the sharpness and its minimizer.
In particular, we calculate $\Delta L$ on $\Gamma_y$ and show
that it is equivalent to $J(U, V)$ from~\Cref{eq:main-J}.
We then prove that, under the Gaussian observation model,
the minimizers of $J$ over $\Gamma_y$ minimize
a weighted nuclear norm on the product matrix $M$.
Let $S_L, S_R$ and $J$ be defined as in~\Cref{sec:mechanism}.

\begin{proposition}[Trace-Hessian identity]\label{prop:trace-Hessian}
If $(U,V)\in\Gamma_y$, then
\begin{equation}
 \tr\nabla^2L(U,V)
 =\tr(U^{\mathsf T}S_LU)+\tr(V^{\mathsf T}S_RV)
 =2J(U,V).
 \label{eq:trace-Hessian}
\end{equation}
\end{proposition}

\begin{proof}
For each observation write
\[
 r_i(U,V)=\ip{A_i}{UV^{\mathsf T}}-y_i.
\]
For perturbations $\Delta U$ and $\Delta V$,
\begin{align*}
 Dr_i(U,V)[\Delta U,0]
 &=\ip{A_i}{\Delta U V^{\mathsf T}}
 =\ip{A_iV}{\Delta U},\\
 Dr_i(U,V)[0,\Delta V]
 &=\ip{A_i}{U\Delta V^{\mathsf T}}
 =\ip{A_i^{\mathsf T}U}{\Delta V}.
\end{align*}
Therefore
\[
 \nabla_Ur_i=A_iV,
 \qquad
 \nabla_Vr_i=A_i^{\mathsf T}U.
\]
Since
$L=(2n)^{-1}\sum_i r_i^2$, differentiating twice gives
\[
 \nabla^2L
 =\frac1n\sum_{i=1}^n
 \left(\nabla r_i\nabla r_i^{\mathsf T}+r_i\nabla^2r_i\right).
\]
At interpolation all $r_i=0$, so the second term vanishes.  Hence
\begin{align*}
 \tr\nabla^2L(U,V)
 &=\frac1n\sum_{i=1}^n
 \left(\norm{A_iV}_{\F}^2+\norm{A_i^{\mathsf T}U}_{\F}^2\right)\\
 &=\frac1n\sum_{i=1}^n
 \left(\tr(V^{\mathsf T}A_i^{\mathsf T}A_iV)
       +\tr(U^{\mathsf T}A_iA_i^{\mathsf T}U)\right)\\
 &=\tr(V^{\mathsf T}S_RV)+\tr(U^{\mathsf T}S_LU),
\end{align*}
which is \eqref{eq:trace-Hessian}.
\end{proof}

The next calculation is 
standard.

\begin{lemma}[Factorization formula for the nuclear norm]\label{lem:nuclear-factor}
For every $M\in\R^{d_1\times d_2}$ and every width $m\ge\rank M$,
\begin{equation}
 \min_{UV^{\mathsf T}=M}
 \frac12\left(\norm U_{\F}^2+\norm V_{\F}^2\right)
 =\norm{M}_*.
 \label{eq:nuclear-factor}
\end{equation}
Here $\norm{M}_*$ is the sum of the singular values of $M$.
\end{lemma}

Using this result, we can can connect the sharpness
$J$ to the weighted
nuclear norm on the product matrix.

\begin{proposition}[The sharpness induces a weighted nuclear norm]\label{prop:weighted-nuclear}
Assume $S_L,S_R\succ0$.  For every matrix $M$ and every $m\ge\rank M$,
\begin{equation}
 \min_{UV^{\mathsf T}=M}J(U,V)
 =\norm{S_L^{1/2}MS_R^{1/2}}_*.
 \label{eq:weighted-nuclear}
\end{equation}
Consequently, because $m\ge d_1+d_2$ is at least the rank of every $d_1\times d_2$ matrix,
\begin{equation}
 \min_{(U,V)\in\Gamma_y}J(U,V)
 =\min_{\mathcal A(M)=y}\norm{S_L^{1/2}MS_R^{1/2}}_*.
 \label{eq:weighted-program}
\end{equation}
\end{proposition}

\begin{proof}
Make the invertible change of variables
\[
 \widetilde U=S_L^{1/2}U,
 \qquad
 \widetilde V=S_R^{1/2}V.
\]
Then
\[
 \widetilde U\widetilde V^{\mathsf T}
 =S_L^{1/2}MS_R^{1/2}
\]
and
\[
 J(U,V)
 =\frac12\left(\norm{\widetilde U}_{\F}^2+\norm{\widetilde V}_{\F}^2\right).
\]
Because multiplication by invertible matrices does not change rank, the transformed product still has rank at most $m$.  Applying \Cref{lem:nuclear-factor} proves \eqref{eq:weighted-nuclear}.  Minimizing this identity over all exact-fit products gives \eqref{eq:weighted-program}.
\end{proof}

\paragraph*{Non-convexity of the sharpness.}
Although $J$ is convex in $(U,V)$, the constrained objective can have
negative curvature on $\Gamma_y$. Indeed, take $d_1=d_2=2$, $m=4$, $n=1$, and
\[
 A_1=\begin{pmatrix}2&0\\0&1\end{pmatrix},
 \qquad y_1=2,
 \qquad S_L=S_R=\begin{pmatrix}4&0\\0&1\end{pmatrix}.
\]
For $|t|<1$, set
\[
 U_t=V_t=\begin{pmatrix}
 \sqrt{1-t^2}&0&0&0\\
 \sqrt{2}\,t&0&0&0
 \end{pmatrix}.
\]
Then
\begin{align*}
 \mathcal A(U_tV_t^{\mathsf T})
 &=2(1-t^2)+2t^2=2,\\
 J(U_t,V_t)
 &=4(1-t^2)+2t^2=4-2t^2.
\end{align*}
At $t=0$, the pair is a constrained critical point, since
\[
 \nabla J(U_0,V_0)
 =2(A_1V_0,A_1^{\mathsf T}U_0)
\] is parallel to $\nabla r_1$.
But the fact that $J(U_t, V_t) < J(U_0, V_0)$
for $t \neq 0$ implies that $(U_0, V_0)$
is not a local minimizer. Thus the restriction of $J$ to $\Gamma_y$ can have
non-minimizing critical points.

\subsection{Regular points and the exact projected vector field}

For the stacked factor state $W=\binom UV$, write
\[
 g(W)=\mathcal A(UV^{\mathsf T})-y.
\]
We identify $W$ with the factor pair $(U,V)$ when convenient.  A feasible state is called \emph{regular} when $Dg(W)$ maps onto $\R^n$.  Direct differentiation gives
\begin{equation}
 Dg(W)[\Delta U,\Delta V]
 =\mathcal A(\Delta U V^{\mathsf T}+U\Delta V^{\mathsf T}).
 \label{eq:Dg}
\end{equation}

\begin{lemma}[A full-row-rank stack is automatically regular]\label{lem:full-stack-regular}
If $W=\binom UV$ has full row rank and $\mathcal A$ has full row rank, then $(U,V)$ is regular.
\end{lemma}

\begin{proof}
A full-row-rank stack has every subset of its rows linearly independent.  In particular, $V$ has full row rank, so $VV^{\mathsf T}$ is invertible.  Given any matrix $N\in\R^{d_1\times d_2}$, choose
\[
 \Delta U=N(VV^{\mathsf T})^{-1}V,
 \qquad
 \Delta V=0.
\]
Then
\[
 \Delta U V^{\mathsf T}+U\Delta V^{\mathsf T}
 =N(VV^{\mathsf T})^{-1}VV^{\mathsf T}=N.
\]
Thus the derivative of the product map $(U,V)\mapsto UV^{\mathsf T}$ is onto the full matrix space.  Composing with the surjective map $\mathcal A$ proves that $Dg$ is onto $\R^n$.
\end{proof}

\begin{proposition}[Exact formula for the projected sharpness flow]\label{prop:projected-flow}
At a regular feasible point, the Euclidean negative-gradient flow of $J$ constrained to $\Gamma_y$ is
\begin{equation}
 \dot U=-S_LU+ZV,
 \qquad
 \dot V=-S_RV+Z^{\mathsf T}U,
 \qquad
 Z=\mathcal A^*(\lambda),
 \label{eq:projected-flow}
\end{equation}
where $\lambda\in\R^n$ is uniquely determined by
\begin{equation}
 \mathcal A(UU^{\mathsf T}Z+ZVV^{\mathsf T})
 =\mathcal A(S_LUV^{\mathsf T}+UV^{\mathsf T}S_R).
 \label{eq:multiplier-eq}
\end{equation}
Along this flow,
\begin{equation}
 \frac d{dt}J(U_t,V_t)
 =-\norm{\operatorname{grad}_{\Gamma_y}J(U_t,V_t)}_{\F}^2,
 \label{eq:J-energy}
\end{equation}
and
\begin{equation}
 \frac d{dt}(U^{\mathsf T}U-V^{\mathsf T}V)
 =-2\bigl(U^{\mathsf T}S_LU-V^{\mathsf T}S_RV\bigr).
 \label{eq:balance-evolution}
\end{equation}
\end{proposition}

\begin{proof}
The Euclidean gradient is
\[
 \nabla J(U,V)=(S_LU,S_RV).
\]
From \eqref{eq:Dg}, if $Z=\mathcal A^*(\lambda)$, then
\begin{align*}
 \ip{\lambda}{Dg[\Delta U,\Delta V]}
 &=\ip{Z}{\Delta U V^{\mathsf T}+U\Delta V^{\mathsf T}}\\
 &=\ip{ZV}{\Delta U}+\ip{Z^{\mathsf T}U}{\Delta V}.
\end{align*}
Hence
\[
 Dg^*(\lambda)=(ZV,Z^{\mathsf T}U).
\]
At a regular point, the orthogonal projection of $-\nabla J$ onto the tangent space $\ker Dg$ has the form
\[
 -(S_LU,S_RV)+Dg^*(\lambda),
\]
with $\lambda$ chosen so that the vector is tangent.  This gives \eqref{eq:projected-flow}, and uniqueness follows because regularity makes $DgDg^*$ invertible.

Differentiate $M=UV^{\mathsf T}$ along \eqref{eq:projected-flow}:
\begin{align*}
 \dot M
 &=(-S_LU+ZV)V^{\mathsf T}
   +U(-S_RV+Z^{\mathsf T}U)^{\mathsf T}\\
 &=-S_LM-MS_R+ZVV^{\mathsf T}+UU^{\mathsf T}Z.
\end{align*}
Tangency is $\mathcal A(\dot M)=0$, which is exactly \eqref{eq:multiplier-eq}.

Since the velocity is minus the orthogonal projection of $\nabla J$ onto the feasible tangent space,
\[
 \frac d{dt}J
 =\ip{\operatorname{grad}_{\Gamma_y}J}{-\operatorname{grad}_{\Gamma_y}J}
 =-\norm{\operatorname{grad}_{\Gamma_y}J}_{\F}^2.
\]
Finally,
\begin{align*}
 \frac d{dt}(U^{\mathsf T}U)
 &=-2U^{\mathsf T}S_LU+U^{\mathsf T}ZV+V^{\mathsf T}Z^{\mathsf T}U,\\
 \frac d{dt}(V^{\mathsf T}V)
 &=-2V^{\mathsf T}S_RV+V^{\mathsf T}Z^{\mathsf T}U+U^{\mathsf T}ZV.
\end{align*}
Subtracting cancels the mixed terms and gives \eqref{eq:balance-evolution}.
\end{proof}

\subsection{The flow cannot lose regularity at a finite time}
Our first task is to prove that, as long
as the flow is started at a regular pair
of matrices, then it remains regular at all future times.

The stacked equation corresponding to \eqref{eq:projected-flow} is
\begin{equation}
 \dot W=B_tW,
 \qquad
 B_t=
 \begin{pmatrix}
 -S_L&Z_t\\
 Z_t^{\mathsf T}&-S_R
 \end{pmatrix}.
 \label{eq:stack-flow}
\end{equation}
The matrix $B_t$ is symmetric.

\begin{proposition}[Global finite-time existence and regularity]\label{prop:global-regularity}
Assume $S_L,S_R\succ0$, $\mathcal A$ has full row rank, and the initial point is feasible with a full-row-rank stack $W_0$.  Then the projected flow exists uniquely for every finite time, remains feasible and regular, and
\begin{equation}
 \det(W_tW_t^{\mathsf T})
 =\det(W_0W_0^{\mathsf T})
  e^{-2t(\tr S_L+\tr S_R)}.
 \label{eq:weighted-det}
\end{equation}
Moreover the factors are uniformly bounded for all $t\ge0$.
\end{proposition}

\begin{proof}
By \Cref{lem:full-stack-regular}, the starting point is regular, so the projected vector field is smooth in a neighborhood and has a unique local solution.  Let $[0,T_{\max})$ be the maximal interval on which this classical solution is defined.

\medskip
\noindent\textbf{Step 1: full row rank persists for every finite time.}
We first derive the formula for the determinant,
using a calculation similar to that of~\cite[Theorem B.2]{varre2024}.
As long as $W_tW_t^{\mathsf T}$ is positive definite, \eqref{eq:stack-flow} gives
\[
 \frac d{dt}(W_tW_t^{\mathsf T})
 =B_tW_tW_t^{\mathsf T}+W_tW_t^{\mathsf T}B_t.
\]
For a differentiable positive-definite matrix $H_t$,
$\frac d{dt}\log\det H_t=\tr(H_t^{-1}\dot H_t)$.  Applying this with $H_t=W_tW_t^{\mathsf T}$ and using cyclicity of trace,
\begin{align*}
 \frac d{dt}\log\det(W_tW_t^{\mathsf T})
 &=2\tr(B_t)=-2(\tr S_L+\tr S_R),
\end{align*}
because the off-diagonal blocks of $B_t$ do not contribute to its trace.  Integration gives \eqref{eq:weighted-det}.  Its right side is strictly positive at every finite time, so the row Gram matrix cannot become singular at a first finite time.  Therefore $W_t$ retains full row rank on $[0,T_{\max})$.

\medskip
\noindent\textbf{Step 2: the factors are uniformly bounded.}
By \eqref{eq:J-energy}, $J(U_t,V_t)\le J(U_0,V_0)$.  Positive definiteness of $S_L,S_R$ gives
\begin{align*}
 J(U_t,V_t)
 &\ge\frac12\min\{\lambda_{\min}(S_L),\lambda_{\min}(S_R)\}
       \left(\norm{U_t}_{\F}^2+\norm{V_t}_{\F}^2\right).
\end{align*}
Therefore
\begin{equation}
 \norm{W_t}_{\F}^2
 \le
 \frac{2J(U_0,V_0)}{\min\{\lambda_{\min}(S_L),\lambda_{\min}(S_R)\}}
 \qquad(0\le t<T_{\max}).
 \label{eq:factor-bound}
\end{equation}

\medskip
\noindent\textbf{Step 3: regularity is quantitatively uniform on each finite interval.}
Fix $T<T_{\max}$.  There are $d_1+d_2$ positive row singular values of $W_t$, and
\[
 \det(W_tW_t^{\mathsf T})=\prod_{j=1}^{d_1+d_2}\sigma_j(W_t)^2.
\]
All singular values other than the smallest are at most $\norm{W_t}_{\op}$.  Combining \eqref{eq:weighted-det} with \eqref{eq:factor-bound},
\begin{equation}
 \inf_{0\le t\le T}\sigma_{\min}(W_t)>0.
 \label{eq:smin-positive}
\end{equation}
We now show that this gives a uniform lower bound on $DgDg^*$.  For $\lambda\in\R^n$, put $Z=\mathcal A^*(\lambda)$.  The formula for $Dg^*$ from the previous proof gives
\[
 \norm{Dg^*\lambda}_{\F}^2
 =\norm{ZV_t}_{\F}^2+\norm{Z^{\mathsf T}U_t}_{\F}^2.
\]
Since $W_tW_t^{\mathsf T}\succeq\sigma_{\min}(W_t)^2I$, both diagonal principal blocks satisfy
\[
 U_tU_t^{\mathsf T}\succeq\sigma_{\min}(W_t)^2I,
 \qquad
 V_tV_t^{\mathsf T}\succeq\sigma_{\min}(W_t)^2I.
\]
Hence
\begin{align*}
 \norm{Dg^*\lambda}_{\F}^2
 &\ge\sigma_{\min}(W_t)^2\norm Z_{\F}^2\\
 &=\sigma_{\min}(W_t)^2\norm{\mathcal A^*\lambda}_{\F}^2\\
 &\ge\sigma_{\min}(W_t)^2\lambda_{\min}(\mathcal A\mathcal A^*)\norm\lambda_2^2.
\end{align*}
The right side is uniformly positive on $[0,T]$ for every nonzero $\lambda$, by \eqref{eq:smin-positive}.  Thus $DgDg^*$ remains uniformly invertible on every finite interval.

\medskip
\noindent\textbf{Step 4: a finite maximal time is impossible.}
At a regular point, the multiplier is
\begin{equation}
 \lambda=(DgDg^*)^{-1}Dg(S_LU,S_RV).
 \label{eq:lambda-formula}
\end{equation}
Suppose $T_{\max}<\infty$.  The determinant identity and the uniform factor bound give a positive lower bound for $\sigma_{\min}(W_t)$ on all of $[0,T_{\max})$, so $DgDg^*$ stays uniformly invertible there.  Formula \eqref{eq:lambda-formula} then bounds the multiplier and hence the projected vector field on the bounded trajectory.  The velocity is therefore bounded, so $(U_t,V_t)$ is Cauchy as $t\uparrow T_{\max}$ and has a finite limit.  The determinant lower bound implies that the limiting stack still has full row rank, hence the limiting point is regular by \Cref{lem:full-stack-regular}.  Local existence from that limit extends the solution beyond $T_{\max}$, a contradiction.  Therefore $T_{\max}=\infty$.

Finally, the vector field is tangent by construction, so
$\frac d{dt}g(U_t,V_t)=0$ and feasibility is preserved.  Full row rank at every finite time and \Cref{lem:full-stack-regular} give regularity at every finite time.
\end{proof}

\subsection{The flow converges to one constrained critical point}
Now that we have shown that the flow remains regular
at all times, we now show that it eventually converges
to a constrained critical point.

\begin{proposition}[Finite tail length and convergence]\label{prop:KL-convergence}
Under the hypotheses of \Cref{prop:global-regularity}, the trajectory has finite Euclidean tail length and converges to a single feasible limit $(U_\infty,V_\infty)$.  The limit is a constrained critical point of $J$.
\end{proposition}

\begin{proof}
The energy identity shows that $J(U_t,V_t)$ decreases and is bounded below by zero.  Let
\[
 J_\infty=\lim_{t\to\infty}J(U_t,V_t).
\]
At every finite time the feasible set is locally a smooth manifold.  The flow velocity is minus the tangent projection of $\nabla J$, so
\begin{equation}
 \dist\bigl(0,\partial(J+\iota_{\Gamma_y})(U_t,V_t)\bigr)
 =\sqrt{\norm{\dot U_t}_{\F}^2+\norm{\dot V_t}_{\F}^2},
 \label{eq:slope-speed}
\end{equation}
and
\begin{equation}
 \frac d{dt}J(U_t,V_t)
 =-\norm{\dot U_t}_{\F}^2-\norm{\dot V_t}_{\F}^2.
 \label{eq:energy-speed}
\end{equation}
Here $\iota_{\Gamma_y}$ is the indicator function of the feasible set.

The factor bound \eqref{eq:factor-bound} makes the trajectory bounded, so its cluster set is compact.  Every cluster point has objective value $J_\infty$.  The function $J+\iota_{\Gamma_y}$ is semialgebraic because $J$ and the equations defining $\Gamma_y$ are polynomial.  The Kurdyka--\L{}ojasiewicz theorem stated in Appendix~\ref{app:kl} therefore gives an increasing concave $C^1$ function $\varphi$ such that, near the compact cluster set and whenever $J>J_\infty$,
\begin{equation}
 \varphi'(J(U,V)-J_\infty)
 \dist\bigl(0,\partial(J+\iota_{\Gamma_y})(U,V)\bigr)
 \ge1.
 \label{eq:KL-used}
\end{equation}
The trajectory eventually stays in this neighborhood; otherwise a sequence of late points outside it would have a convergent subsequence whose limit is itself a cluster point, a contradiction.

If $J$ reaches $J_\infty$ at finite time, \eqref{eq:energy-speed} forces zero velocity thereafter, so convergence is immediate.  Otherwise combine \eqref{eq:KL-used}, \eqref{eq:slope-speed}, and \eqref{eq:energy-speed}:
\begin{align*}
 -\frac d{dt}\varphi(J(U_t,V_t)-J_\infty)
 &=\varphi'(J-J_\infty)
   \bigl(\norm{\dot U_t}_{\F}^2+\norm{\dot V_t}_{\F}^2\bigr)\\
 &\ge\sqrt{\norm{\dot U_t}_{\F}^2+\norm{\dot V_t}_{\F}^2}.
\end{align*}
Integrating from a sufficiently large time $T$ gives
\[
 \int_T^\infty
 \sqrt{\norm{\dot U_t}_{\F}^2+\norm{\dot V_t}_{\F}^2}\,dt
 <\infty.
\]
Thus the trajectory is Cauchy and converges to a single feasible limit.

Finally, integrating \eqref{eq:energy-speed} over $[0,\infty)$ gives a finite integral of the squared speed.  Hence there is a sequence $t_j\to\infty$ along which the speed tends to zero.  By \eqref{eq:slope-speed}, there are subgradients of $J+\iota_{\Gamma_y}$ at $(U_{t_j},V_{t_j})$ tending to zero.  Closedness of the limiting subdifferential then gives
\[
 0\in\partial(J+\iota_{\Gamma_y})(U_\infty,V_\infty).
\]
At a regular limit this is precisely the usual Lagrange-multiplier first-order condition.
\end{proof}

\begin{lemma}[Every limiting factorization is weighted-balanced]\label{lem:limit-balanced}
The limit in \Cref{prop:KL-convergence} satisfies
\begin{equation}
 U_\infty^{\mathsf T}S_LU_\infty
 =V_\infty^{\mathsf T}S_RV_\infty.
 \label{eq:weighted-balance}
\end{equation}
\end{lemma}

\begin{proof}
Integrate \eqref{eq:balance-evolution} from $0$ to $t$ and divide by $t$:
\begin{align*}
 &\frac{U_t^{\mathsf T}U_t-V_t^{\mathsf T}V_t
       -U_0^{\mathsf T}U_0+V_0^{\mathsf T}V_0}{t}\\
 &\qquad=-\frac2t\int_0^t
 \bigl(U_s^{\mathsf T}S_LU_s-V_s^{\mathsf T}S_RV_s\bigr)\,ds.
\end{align*}
The numerator on the left converges and is therefore bounded, so the left side tends to zero.  The integrand on the right converges to
\[
 U_\infty^{\mathsf T}S_LU_\infty
 -V_\infty^{\mathsf T}S_RV_\infty.
\]
A convergent function and its long-time average have the same limit.  Therefore the displayed limit must be zero, proving \eqref{eq:weighted-balance}.
\end{proof}

\subsection{Why an incorrect weighted-balanced exact fit is regular almost surely}

For each $0\le k\le\min(d_1,d_2)$, the set of rank-$k$ matrices is a smooth manifold.  For a rank-$k$ matrix with compact SVD $M=E\Sigma F^{\mathsf T}$, write $T_M$ for its tangent space in this manifold.  Explicitly,
\begin{equation}
 T_M
 =\{EB^{\mathsf T}+CF^{\mathsf T}:B\in\R^{d_2\times k},\ C\in\R^{d_1\times k}\}.
 \label{eq:rank-tangent}
\end{equation}

\begin{proposition}[Generic fixed-rank transversality]\label{prop:transversality}
Except for a Lebesgue-null set of linear sensing maps $\mathcal A$, the following holds simultaneously for every $k$: if $\rank M=k$, $M\ne M_\star$, and
$\mathcal A(M)=\mathcal A(M_\star)$, then
\begin{equation}
 \mathcal A(T_M)=\R^n.
 \label{eq:rank-transversality}
\end{equation}
In particular, the property holds almost surely for Gaussian sensing.
\end{proposition}

\begin{proof}
Fix $k$.  Let $\mathscr L$ be the vector space of linear maps from matrix space to $\R^n$.  On the product of $\mathscr L$ with the rank-$k$ manifold excluding $M_\star$, define
\[
 F_k(\mathcal A,M)=\mathcal A(M-M_\star).
\]
At any point of its domain and for any $v\in\R^n$, define a perturbation of the sensing map by
\[
 \Delta\mathcal A(X)
 =v\,\frac{\ip{M-M_\star}{X}}{\norm{M-M_\star}_{\F}^2}.
\]
Then
\[
 D_{\mathcal A}F_k(\mathcal A,M)[\Delta\mathcal A]=v.
\]
Thus the derivative in the parameter variable is onto everywhere.  \Cref{prop:external-transversality} therefore implies that, for almost every fixed $\mathcal A$, the derivative in the $M$ variable is onto at every zero of $F_k$.  But
\[
 D_MF_k(\mathcal A,M)[H]=\mathcal A(H),
\]
so the conclusion is exactly \eqref{eq:rank-transversality}.  There are only finitely many possible ranks $k$, so we can impose the property simultaneously for all $k$.  Finally, the Gaussian law has a density on $\mathscr L$, so it avoids the exceptional Lebesgue-null set with probability one.
\end{proof}

We need one elementary fact about balanced factorizations.  In the next lemma, the word ``balanced'' refers to ordinary Euclidean balance, $\widetilde U^{\mathsf T}\widetilde U=\widetilde V^{\mathsf T}\widetilde V$.

\begin{lemma}[Balanced factors have the canonical row geometry]\label{lem:balanced-geometry}
If $\widetilde M=\widetilde U\widetilde V^{\mathsf T}$ and
$\widetilde U^{\mathsf T}\widetilde U=\widetilde V^{\mathsf T}\widetilde V$, then
\[
 \widetilde U\widetilde U^{\mathsf T}=(\widetilde M\widetilde M^{\mathsf T})^{1/2},
 \qquad
 \widetilde V\widetilde V^{\mathsf T}=(\widetilde M^{\mathsf T}\widetilde M)^{1/2}.
\]
If $\widetilde M=E\Sigma F^{\mathsf T}$ has rank $k>0$, then for some $R\in\R^{m\times k}$ with $R^{\mathsf T}R=I_k$,
\begin{equation}
 \widetilde U=E\Sigma^{1/2}R^{\mathsf T},
 \qquad
 \widetilde V=F\Sigma^{1/2}R^{\mathsf T}.
 \label{eq:balanced-form}
\end{equation}
\end{lemma}

\begin{proof}
Balance gives
\[
 \widetilde M\widetilde M^{\mathsf T}
 =\widetilde U\widetilde V^{\mathsf T}\widetilde V\widetilde U^{\mathsf T}
 =\widetilde U(\widetilde U^{\mathsf T}\widetilde U)\widetilde U^{\mathsf T}
 =(\widetilde U\widetilde U^{\mathsf T})^2.
\]
The positive-semidefinite square root is unique, so
$\widetilde U\widetilde U^{\mathsf T}=(\widetilde M\widetilde M^{\mathsf T})^{1/2}$.  The second identity is identical with the roles interchanged.

If $\widetilde M=E\Sigma F^{\mathsf T}$, the first identity says that $\widetilde U$ has column space $\operatorname{span}(E)$ and nonzero singular values equal to the square roots of the diagonal entries of $\Sigma$.  Thus
$\widetilde U=E\Sigma^{1/2}R_U^{\mathsf T}$ for some $R_U$ with orthonormal columns.  Similarly
$\widetilde V=F\Sigma^{1/2}R_V^{\mathsf T}$.  Multiplying these factors gives
\[
 E\Sigma^{1/2}R_U^{\mathsf T}R_V\Sigma^{1/2}F^{\mathsf T}
 =E\Sigma F^{\mathsf T},
\]
so $R_U^{\mathsf T}R_V=I_k$.  Two matrices with orthonormal columns whose cross Gram is the identity must be equal, so $R_U=R_V=:R$, proving \eqref{eq:balanced-form}.
\end{proof}

\begin{lemma}[Weighted-balanced factors generate every fixed-rank tangent direction]\label{lem:balanced-tangent}
Suppose $S_L,S_R\succ0$, $M=UV^{\mathsf T}$ has rank $k$, and
\begin{equation}
 U^{\mathsf T}S_LU=V^{\mathsf T}S_RV.
 \label{eq:weighted-balance-assumption}
\end{equation}
Then
\begin{equation}
 \{\Delta U V^{\mathsf T}+U\Delta V^{\mathsf T}:\Delta U,\Delta V\}
 =T_M.
 \label{eq:factor-tangent}
\end{equation}
\end{lemma}

\begin{proof}
Whiten the factors:
\[
 \widetilde U=S_L^{1/2}U,
 \qquad
 \widetilde V=S_R^{1/2}V,
 \qquad
 \widetilde M=S_L^{1/2}MS_R^{1/2}.
\]
Condition \eqref{eq:weighted-balance-assumption} becomes ordinary balance.  Since the change of coordinates is invertible, it preserves rank and maps fixed-rank tangent spaces bijectively.  It is enough to prove the result in the whitened variables.

If $k=0$, balance forces both factors to be zero and both sides of \eqref{eq:factor-tangent} are $\{0\}$.  Assume $k>0$.  Let
$\widetilde M=E\Sigma F^{\mathsf T}$.  By \Cref{lem:balanced-geometry},
\[
 \widetilde U=E\Sigma^{1/2}R^{\mathsf T},
 \qquad
 \widetilde V=F\Sigma^{1/2}R^{\mathsf T}
\]
for some $R^{\mathsf T}R=I_k$.

An arbitrary tangent vector has the form $EB^{\mathsf T}+CF^{\mathsf T}$.  Choose
\[
 \Delta\widetilde U=C\Sigma^{-1/2}R^{\mathsf T},
 \qquad
 \Delta\widetilde V=B\Sigma^{-1/2}R^{\mathsf T}.
\]
Then
\[
 \Delta\widetilde U\,\widetilde V^{\mathsf T}
 +\widetilde U\,\Delta\widetilde V^{\mathsf T}
 =CF^{\mathsf T}+EB^{\mathsf T}.
\]
Thus every fixed-rank tangent vector is generated by factor perturbations.  Conversely, because the row space of $\widetilde V^{\mathsf T}$ is contained in $\operatorname{span}(F)$ and the column space of $\widetilde U$ is contained in $\operatorname{span}(E)$, every factor perturbation has the form $CF^{\mathsf T}+EB^{\mathsf T}$ and hence lies in the tangent space.  Undoing the whitening proves \eqref{eq:factor-tangent}.
\end{proof}

\begin{corollary}[An incorrect weighted-balanced exact fit is regular]\label{cor:wrong-regular}
Assume the transversality property of \Cref{prop:transversality}.  If a feasible factor pair is weighted-balanced and has product $M\ne M_\star$, then it is regular.
\end{corollary}

\begin{proof}
By \Cref{lem:balanced-tangent}, the image of the derivative of the product map is $T_M$.  Applying $\mathcal A$ and using \eqref{eq:rank-transversality} gives all of $\R^n$, which is exactly regularity of $Dg$.
\end{proof}

\subsection{An incorrect critical limit would force exponential growth}

At a regular constrained critical point, there is a multiplier $\lambda$ and $Z=\mathcal A^*(\lambda)$ such that
\begin{equation}
 S_LU=ZV,
 \qquad
 S_RV=Z^{\mathsf T}U.
 \label{eq:KKT}
\end{equation}

\begin{lemma}[A negative-semidefinite block coefficient is a global optimality certificate]\label{lem:dual-cert}
At a regular critical point satisfying \eqref{eq:KKT}, suppose
\begin{equation}
 \begin{pmatrix}
 -S_L&Z\\Z^{\mathsf T}&-S_R
 \end{pmatrix}\preceq0.
 \label{eq:block-neg}
\end{equation}
Then $(U,V)$ globally minimizes $J$ over $\Gamma_y$, and its product globally minimizes \eqref{eq:weighted-program}.
\end{lemma}

\begin{proof}
Congruence by $\diag(S_L^{-1/2},S_R^{-1/2})$ shows that \eqref{eq:block-neg} is equivalent to
\[
 \begin{pmatrix}
 -I&S_L^{-1/2}ZS_R^{-1/2}\\
 S_R^{-1/2}Z^{\mathsf T}S_L^{-1/2}&-I
 \end{pmatrix}\preceq0.
\]
The negative of this matrix has quadratic form
\[
 \norm x_2^2+\norm y_2^2
 -2\ip{x}{S_L^{-1/2}ZS_R^{-1/2}y}.
\]
This is nonnegative for every $x,y$ if and only if
\begin{equation}
 \norm{S_L^{-1/2}ZS_R^{-1/2}}_{\op}\le1.
 \label{eq:dual-op}
\end{equation}
Indeed, the inequality $2|\ip{x}{Cy}|\le\norm x^2+\norm y^2$ follows from $\norm C\le1$, and conversely taking unit singular vectors attaining $\norm{C}_{\op}$ gives the reverse implication.

Take Frobenius inner products of the two KKT equations with $U$ and $V$:
\[
 \tr(U^{\mathsf T}S_LU)=\ip{Z}{UV^{\mathsf T}},
 \qquad
 \tr(V^{\mathsf T}S_RV)=\ip{Z}{UV^{\mathsf T}}.
\]
Hence
\begin{equation}
 J(U,V)=\ip{Z}{UV^{\mathsf T}}.
 \label{eq:J-dual-value}
\end{equation}
For any feasible matrix $N$,
\[
 \ip{Z}{N}
 =\ip{\lambda}{\mathcal A(N)}
 =\ip{\lambda}{y}
 =\ip{Z}{UV^{\mathsf T}}
 =J(U,V).
\]
By \eqref{eq:dual-op} and nuclear/operator duality,
\begin{align*}
 \norm{S_L^{1/2}NS_R^{1/2}}_*
 &\ge
 \ip{S_L^{-1/2}ZS_R^{-1/2}}
    {S_L^{1/2}NS_R^{1/2}}\\
 &=\ip{Z}{N}=J(U,V).
\end{align*}
On the other hand, \Cref{prop:weighted-nuclear} gives, for the current product,
\[
 \norm{S_L^{1/2}UV^{\mathsf T}S_R^{1/2}}_*
 \le J(U,V).
\]
The preceding lower bound applied to $N=UV^{\mathsf T}$ gives the reverse inequality.  Thus equality holds at the current product, while every feasible product has weighted nuclear norm at least this value.  The current product is therefore globally optimal for \eqref{eq:weighted-program}, and the current factorization is globally optimal for $J$.
\end{proof}

\begin{lemma}[A positive limiting eigenvalue creates persistent exponential expansion]\label{lem:persistent-expansion}
Let $B:[0,\infty)\to\R^{q\times q}$ be continuous and symmetric, with $B(t)\to B_\infty$.  If $0<\beta<\lambda_{\max}(B_\infty)$, then for some $T<\infty$ the fundamental matrix $\Psi(t,T)$ solving
\[
 \partial_t\Psi(t,T)=B(t)\Psi(t,T),
 \qquad \Psi(T,T)=I,
\]
satisfies
\begin{equation}
 \norm{\Psi(t,T)}_{\op}\ge e^{\beta(t-T)}
 \qquad(t\ge T).
 \label{eq:persistent-growth}
\end{equation}
\end{lemma}

\begin{proof}
Choose $\theta$ with
$\beta<\theta<\lambda_{\max}(B_\infty)$ and $\theta$ not an eigenvalue of $B_\infty$.  Let $E_+$ be the sum of eigenspaces with eigenvalues above $\theta$, and let $E_-=E_+^\perp$.  Put
\[
 a=\lambda_{\min}(B_\infty|_{E_+}),
 \qquad
 b=\lambda_{\max}(B_\infty|_{E_-}),
\]
so $a>\theta>b$.

Because $B(t)\to B_\infty$, choose $T$ so that
\[
 d:=\sup_{t\ge T}\norm{B(t)-B_\infty}_{\op}
 <\min\left\{\frac{a-b}{4},\frac{a-\beta}{2}\right\}.
\]
For a solution $x=u+v$ with $u\in E_+$ and $v\in E_-$, the one-sided derivatives of the norms satisfy
\begin{align*}
 D^-\norm u_2&\ge a\norm u_2-d(\norm u_2+\norm v_2),\\
 D^+\norm v_2&\le b\norm v_2+d(\norm u_2+\norm v_2).
\end{align*}
At a time when $\norm v_2=\norm u_2$, subtraction gives
\[
 D^+(\norm v_2-\norm u_2)
 \le(b-a+4d)\norm u_2<0.
\]
Thus the region $\norm v_2\le\norm u_2$ is forward invariant.

Start at time $T$ from any unit vector in $E_+$.  Then $v(T)=0$.  Throughout the evolution,
\begin{align*}
 D^-\norm u_2
 &\ge a\norm u_2-d(\norm u_2+\norm v_2)\\
 &\ge(a-2d)\norm u_2\\
 &\ge\beta\norm u_2.
\end{align*}
Hence $\norm u(t)\ge e^{\beta(t-T)}$.  Since $u\perp v$, also $\norm x(t)\ge\norm u(t)$.  Taking the supremum over unit initial vectors gives \eqref{eq:persistent-growth}.
\end{proof}

\begin{proposition}[Global convergence of the sharpness flow]\label{prop:sharpness-global}
Under the four fixed-instance assumptions listed at the beginning of this section, if the sharpness flow starts from any feasible factor pair with full-row-rank stack, then
\begin{equation}
 U_tV_t^{\mathsf T}\longrightarrow M_\star.
 \label{eq:flow-to-target}
\end{equation}
\end{proposition}

\begin{proof}
By \Cref{prop:global-regularity}, the trajectory exists for every finite time, is feasible and regular, and remains bounded.  By \Cref{prop:KL-convergence}, the factors converge to one feasible constrained critical point $(U_\infty,V_\infty)$.  By \Cref{lem:limit-balanced}, that limit is weighted-balanced.

Suppose for contradiction that
\[
 M_\infty:=U_\infty V_\infty^{\mathsf T}\ne M_\star.
\]
By \Cref{cor:wrong-regular}, the limiting factor pair is regular.  Therefore the limiting criticality condition is an ordinary KKT condition: there is a unique multiplier $\lambda_\infty$ and
$Z_\infty=\mathcal A^*(\lambda_\infty)$ satisfying \eqref{eq:KKT} at the limit.

Near a regular point, $DgDg^*$ is invertible and the multiplier used by the flow is the smooth function \eqref{eq:lambda-formula}.  Since the factors converge, we have
\[
 \lambda_t\to\lambda_\infty,
 \qquad
 Z_t\to Z_\infty.
\]
Because $M_\star$ is the \emph{unique} global minimizer of the weighted nuclear-norm problem, the limiting product $M_\infty\ne M_\star$ is not globally optimal.  By \Cref{lem:dual-cert}, the limiting block matrix
\[
 B_\infty=
 \begin{pmatrix}
 -S_L&Z_\infty\\
 Z_\infty^{\mathsf T}&-S_R
 \end{pmatrix}
\]
cannot be negative semidefinite.  Since it is symmetric, it must have a strictly positive largest eigenvalue.

Choose $0<\beta<\lambda_{\max}(B_\infty)$.  The coefficient matrices $B_t$ in \eqref{eq:stack-flow} converge to $B_\infty$, so \Cref{lem:persistent-expansion} gives $T$ such that
\[
 \norm{\Psi(t,T)}_{\op}\ge e^{\beta(t-T)},
 \qquad t\ge T,
\]
where $\Psi$ is the fundamental matrix of the stack equation.  Since
$W_t=\Psi(t,T)W_T$ and $W_T$ has full row rank, its smallest row singular value is positive.  For every matrix $R$ and every full-row-rank $W_T$,
\begin{equation}
 \norm{RW_T}_{\op}\ge\sigma_{\min}(W_T)\norm{R}_{\op}.
 \label{eq:RW-lower}
\end{equation}
Indeed, choose a unit vector $x$ with $\norm{Rx}=\norm{R}_{\op}$.  Since $W_T$ is onto from $\R^m$ to $\R^{d_1+d_2}$, there is $z$ with $W_Tz=x$ and $\norm z\le1/\sigma_{\min}(W_T)$.  Then
\[
 \norm{RW_T}_{\op}
 \ge\frac{\norm{RW_Tz}_2}{\norm z_2}
 \ge\sigma_{\min}(W_T)\norm{R}_{\op}.
\]
Applying this to $R=\Psi(t,T)$ gives
\[
 \norm{W_t}_{\op}
 \ge\sigma_{\min}(W_T)e^{\beta(t-T)}.
\]
Thus the factor stack grows exponentially.  This contradicts the uniform factor bound \eqref{eq:factor-bound}.  The assumption $M_\infty\ne M_\star$ is impossible, proving \eqref{eq:flow-to-target}.
\end{proof}

\section{From label noise to the projected sharpness flow}
\label{sec:label noise}

 In this section, we prove that
 label noise SGD does indeed converge to the
 sharpness flow studied in the previous section.
 In the final section, Section~\ref{subsec:proof_of_main}, we deduce~\Cref{thm:main}.

\subsection{Exact centering and exact covariance}

For a stacked factor state $W=\binom UV$, with $M(W)=UV^{\mathsf T}$, define the residual of the $i$th measurement by
\[
 r_i(W)=\ip{A_i}{UV^{\mathsf T}}-y_i.
\]
A direct differentiation gives
\begin{equation}
 \nabla r_i(W)
 =\begin{pmatrix}A_iV\\ A_i^{\mathsf T}U\end{pmatrix}.
 \label{eq:residual-gradient}
\end{equation}
For a sampled index $i$ and a fresh perturbation $\xi\in\{-\sigma,+\sigma\}$,
\[
 \ell_{i,\xi}(W)=\frac12(r_i(W)-\xi)^2,
\]
so
\begin{equation}
 \nabla\ell_{i,\xi}(W)
 =(r_i(W)-\xi)\nabla r_i(W).
 \label{eq:sample-gradient}
\end{equation}
Averaging over the $2n$ equally likely states $(i,\xi)$ gives
\[
 \frac1{2n}\sum_{i=1}^n\sum_{\xi\in\{-\sigma,+\sigma\}}
 \ell_{i,\xi}(W)
 =L(W)+\frac{\sigma^2}{2}.
\]
The additive constant disappears after differentiation.  Hence the average sampled gradient is exactly $\nabla L$.

To put the recursion into the centered form used by the slow-time theorem, define
\begin{equation}
 \omega_{i,\xi}(W)
 =\frac{\nabla\ell_{i,\xi}(W)-\nabla L(W)}{\sqrt{2n}}.
 \label{eq:omega}
\end{equation}
Then, identically for every ambient factor state,
\begin{equation}
 \sum_{i=1}^n\sum_{\xi\in\{-\sigma,+\sigma\}}
 \omega_{i,\xi}(W)=0,
 \qquad
 \nabla L(W)+\sqrt{2n}\,\omega_{i,\xi}(W)
 =\nabla\ell_{i,\xi}(W).
 \label{eq:exact-centering}
\end{equation}
Using \eqref{eq:sample-gradient}, the centered fluctuation can also be written as
\[
 \sqrt{2n}\,\omega_{i,\xi}
 =r_i\nabla r_i-\nabla L-\xi\nabla r_i.
\]
The first two terms are the fluctuation caused by sampling $i$.  They disappear on the interpolation set, but keeping them is essential for exact centering away from that set.

Now let $W\in\Gamma_y$.  Then every $r_i(W)=0$ and $\nabla L(W)=0$, so
\[
 \sqrt{2n}\,\omega_{i,\xi}(W)
 =-\xi\nabla r_i(W).
\]
Therefore
\begin{align}
 \sum_{i=1}^n\sum_{\xi\in\{-\sigma,+\sigma\}}
 \omega_{i,\xi}\omega_{i,\xi}^{\mathsf T}
 &=\frac1{2n}\sum_{i=1}^n\sum_{\xi\in\{-\sigma,+\sigma\}}
   \xi^2\nabla r_i\nabla r_i^{\mathsf T}\notag\\
 &=\frac{\sigma^2}{n}\sum_{i=1}^n
   \nabla r_i\nabla r_i^{\mathsf T}.
 \label{eq:centered-covariance}
\end{align}
On the other hand, differentiating
$L=(2n)^{-1}\sum_i r_i^2$ twice gives
\[
 \nabla^2L
 =\frac1n\sum_{i=1}^n
   \bigl(\nabla r_i\nabla r_i^{\mathsf T}+r_i\nabla^2r_i\bigr).
\]
At interpolation the second term vanishes, and hence
\begin{equation}
 \nabla^2L(W)
 =\frac1n\sum_{i=1}^n\nabla r_i(W)\nabla r_i(W)^{\mathsf T}.
 \label{eq:hessian-as-jacobian}
\end{equation}
Combining \eqref{eq:centered-covariance} and \eqref{eq:hessian-as-jacobian}, the covariance entering the slow-time theorem is exactly
\begin{equation}
 \sum_{i,\xi}\omega_{i,\xi}(W)\omega_{i,\xi}(W)^{\mathsf T}
 =\sigma^2\nabla^2L(W),
 \qquad W\in\Gamma_y.
 \label{eq:covariance-equals-Hessian}
\end{equation}

\subsection{A regular deterministic endpoint from any full-stack initialization}

We first verify that the starting point of sharpness
is regular by showing that the gradient
flow preserves regularity.
In particular, we study the dynamics
\begin{equation}
 \dot U=-\nabla\ell(UV^{\mathsf T})V,
 \qquad
 \dot V=-\nabla\ell(UV^{\mathsf T})^{\mathsf T}U.
 \label{eq:factor-GF-original}
\end{equation}
\begin{proposition}[Full-stack initialization gives a regular interpolating endpoint]
\label{prop:full-stack-clean-GF}
Assume that $\mathcal A$ has full row rank and that
$W_0=\binom{U_0}{V_0}$ has full row rank.  Then deterministic factor gradient
flow \eqref{eq:factor-GF-original} is global and converges in factor space to
an exact fit
\[
 W_{\rm det}=\binom{U_{\rm det}}{V_{\rm det}}.
\]
Moreover, $W_{\rm det}$ has full row rank and hence is a regular point of
$\Gamma_y$.
\end{proposition}

\begin{proof}
Put
\[
 C_0=U_0^{\mathsf T}U_0-V_0^{\mathsf T}V_0.
\]
Let the eigenvalues of a symmetric matrix be ordered nonincreasingly.  Since
$W_0$ has full row rank, $C_0=W_0^{\mathsf T}JW_0$, where
$J=\operatorname{diag}(I_{d_1},-I_{d_2})$.
Hence $C_0$ has $d_1$ positive eigenvalues,
$d_2$ negative eigenvalues, and $m - d_1 - d_2$ zero eigenvalues.
Indeed, if $R$ is any right inverse of $W_0$, then
\[
 R^{\mathsf T}C_0R=J,
\]
so $C_0$ has at least $d_1$ positive and at least $d_2$ negative eigenvalues;
on the other hand $\rank(C_0)\le d_1+d_2$.  Therefore
\begin{equation}
 \gamma_U:=\lambda_{d_1}(C_0)>0,
 \qquad
 \gamma_V:=\lambda_{d_2}(-C_0)>0.
 \label{eq:full-stack-gammas}
\end{equation}

Let $W_t=\binom{U_t}{V_t}$ be the maximal solution of the deterministic
factor flow.  A direct
calculation gives the usual balance invariant
\begin{equation}
 \frac d{dt}\left(U_t^{\mathsf T}U_t-V_t^{\mathsf T}V_t\right)=0,
 \qquad
 U_t^{\mathsf T}U_t-V_t^{\mathsf T}V_t=C_0.
 \label{eq:clean-balance-invariant}
\end{equation}
Consequently
\[
 C_0\preceq U_t^{\mathsf T}U_t,
 \qquad
 -C_0\preceq V_t^{\mathsf T}V_t.
\]
Eigenvalue monotonicity under the Loewner order and
\eqref{eq:full-stack-gammas} yield, throughout the maximal interval,
\begin{equation}
 \sigma_{\min}(U_t)^2\ge\gamma_U,
 \qquad
 \sigma_{\min}(V_t)^2\ge\gamma_V.
 \label{eq:uniform-factor-smin}
\end{equation}
In particular both factors remain full row rank.  Also,
$C_0=W_t^{\mathsf T}JW_t$ has rank $d_1+d_2$, so
$\rank(W_t)\ge d_1+d_2$; hence the stack remains full row rank as well.

Now differentiate the loss along gradient flow. Write $G_t := \nabla \ell(M_t)$. Using
$\dot U_t=-G_tV_t$ and $\dot V_t=-G_t^{\mathsf T}U_t$ gives
\begin{align*}
 \frac d{dt}L(U_t,V_t)
 &=-\norm{G_tV_t}_{\F}^2-\|G_t^{\mathsf T}U_t\|_{\F}^2\\
 &\le-(\gamma_U+\gamma_V)\norm{G_t}_{\F}^2.
\end{align*}
But since the eigenvalues of $\mathcal A\mathcal A^*/n$ lie in $[\mu_{\mathcal A}^-,\mu_{\mathcal A}^+]$ and
$\ell(M_t)=\norm{r_t}_2^2/(2n)$,
\begin{equation}
 2\mu_{\mathcal A}^-\ell(M_t)
 \le \norm{\nabla\ell(M_t)}_{\F}^2
 \le 2\mu_{\mathcal A}^+\ell(M_t).
 \label{eq:grad-loss-equiv}
\end{equation}
Hence
$\norm{G_t}_{\F}^2\ge2\mu_{\mathcal A}^-L(U_t,V_t)$, and therefore
\begin{equation}
 L(U_t,V_t)
 \le L(U_0,V_0)
 e^{-2(\gamma_U+\gamma_V)\mu_{\mathcal A}^-t}.
 \label{eq:full-stack-loss-decay}
\end{equation}
Let $[0,T_{\max})$ be the maximal interval of existence.
Combining these two inequalities shows that
\begin{equation}
 \int_0^{T_{\max}}\norm{G_t}_{\F}\,dt
 \le
 \frac{\sqrt{2\mu_{\mathcal A}^+L(U_0,V_0)}}
      {(\gamma_U+\gamma_V)\mu_{\mathcal A}^-}
 <\infty.
 \label{eq:full-stack-grad-integrable}
\end{equation}

In stacked form the factor flow is
\[
 \dot W_t=-K_tW_t,
 \qquad
 K_t=\begin{pmatrix}0&G_t\\G_t^{\mathsf T}&0\end{pmatrix},
 \qquad
 \norm{K_t}_{\op}=\norm{G_t}_{\op}\le\norm{G_t}_{\F}.
\]
Gronwall's inequality and
\eqref{eq:full-stack-grad-integrable} give a uniform
bound for $W_t$ on $[0,T_{\max})$.
Since the vector field is polynomial, this implies
$T_{\max}=\infty$.
Consequently,
\[
 \int_0^\infty\|\dot W_t\|_{\F}\,dt
 \le
 \left(\sup_{t\ge0}\|W_t\|_{\F}\right)
 \int_0^\infty\norm{G_t}_{\F}\,dt
 <\infty.
\]
Hence $W_t$ converges to a limit $W_{\rm det}$.  By
\eqref{eq:full-stack-loss-decay}, its product interpolates the data.  Finally,
continuity in \eqref{eq:clean-balance-invariant} gives
$C_0=W_{\rm det}^{\mathsf T}JW_{\rm det}$, whose rank is $d_1+d_2$.
Therefore $W_{\rm det}$ has full row rank.  Regularity follows from
\Cref{lem:full-stack-regular}.
\end{proof}

\subsection{The stopped slow-time limit, with the stopping removed}

For the noisy recursion \eqref{eq:main-noisy-sgd}, write its factor iterate as $W_k^\eta$.  The slow-time theorem removes the rapidly contracting deterministic motion by considering the compensated process
\begin{equation}
 \widehat Y^\eta(s)
 =W^\eta_{\lfloor s/\eta^2\rfloor}
 -W^{\rm det}\!\left(\eta\lfloor s/\eta^2\rfloor;W_0\right)
 +\Phi(W_0).
 \label{eq:compensated}
\end{equation}
The second term is the deterministic transient at fast time
$\eta\lfloor s/\eta^2\rfloor$.  For every fixed $s>0$ this fast time is asymptotic to $s/\eta$ and therefore goes to infinity as $\eta\downarrow0$.
The following result applies the framework of~\cite{li2022}
to our setting.

\begin{proposition}[Label noise SGD converges to the sharpness flow on slow time]
\label{prop:slow-coupling}
Fix a sensing instance with $\mathcal A$ of full row rank
and $S_L,S_R\succ0$, and suppose that the initialization
$W_0$ has full row rank. Define
\[
 \mathcal U
 =\{W\in\R^{(d_1+d_2)\times m}:\rank(W)=d_1+d_2\},
 \qquad
 \Gamma_{\mathrm{full}}=\Gamma_y\cap\mathcal U.
\]
Fix $S>0$ and suppose $K\Subset\mathcal U$
is compact and
its interior contains the reference deterministic trajectory,
including its endpoint, and the limiting path $Y([0,S])$
defined below.  Then, after stopping at the first slow time at which \eqref{eq:compensated} leaves $\operatorname{int}K$, the compensated process converges in probability, uniformly for $0\le s\le S$, to the unique solution of
\begin{equation}
 \frac{dY}{ds}
 =-\frac{\sigma^2}{4}\operatorname{grad}_{\Gamma_y}
       \tr\nabla^2L(Y)
 =-\frac{\sigma^2}{2}\operatorname{grad}_{\Gamma_y}J(Y),
 \qquad
 Y(0)=\Phi(W_0).
 \label{eq:slow-limit}
\end{equation}
The probability of hitting the stopping boundary before $S$ tends to zero.  Consequently the \emph{actual} terminal iterate satisfies
\begin{equation}
 W^\eta_{\lfloor S/\eta^2\rfloor}
 \longrightarrow Y(S)
 \quad\text{in probability as }\eta\downarrow0.
 \label{eq:actual-slow-limit}
\end{equation}
\end{proposition}

\begin{proof}

\medskip
\noindent\textbf{Verifying the assumptions of~\cite{li2022}.}
We apply the result of~\cite{li2022} with the manifold
$\Gamma_{\mathrm{full}}$ and its neighborhood $\mathcal U$.
By \Cref{lem:full-stack-regular}, $Dg(W)$ is onto at every
$W\in\Gamma_{\mathrm{full}}$. Hence the regular level-set
theorem implies that $\Gamma_{\mathrm{full}}$ is a smooth
submanifold of codimension $n$. Moreover,
\eqref{eq:hessian-as-jacobian} gives
\[
 \nabla^2L(W)=\frac1nDg(W)^*Dg(W),
 \qquad W\in\Gamma_{\mathrm{full}}.
\]
Thus the Hessian has rank $n$ everywhere on
$\Gamma_{\mathrm{full}}$, and its kernel is
$T_W\Gamma_{\mathrm{full}}=\ker Dg(W)$.
This verifies Assumption~3.1 of~\cite{li2022}.
By \Cref{prop:full-stack-clean-GF},  gradient
flow starting from any point of $\mathcal U$ converges to
a point of $\Gamma_{\mathrm{full}}$.
This verifies Assumption~3.2 of~\cite{li2022}, and
the endpoint map $\Phi$ is therefore $C^2$ on $\mathcal U$
by Lemma~B.1 therein.
Since $\Gamma_{\mathrm{full}}$ is relatively open in
$\Gamma_y$, their tangent spaces agree at every point of
$\Gamma_{\mathrm{full}}$.

\medskip
\noindent\textbf{Noise covariance and identification of the limit.}
By \eqref{eq:covariance-equals-Hessian}, on
$\Gamma_{\mathrm{full}}$ the exact centered covariance equals
$\sigma^2\nabla^2L$ and has constant rank $n$.  The label noise specialization of the external theorem therefore identifies every stopped subsequential limit with
\[
 \frac{dY}{ds}
 =-\frac{\sigma^2}{4}\operatorname{grad}_{\Gamma_y}
       \tr\nabla^2L(Y).
\]
By \Cref{prop:trace-Hessian}, $\frac12\tr\nabla^2L=J$ on $\Gamma_y$, which gives the second equality in \eqref{eq:slow-limit}.  On the localized regular set the projected vector field is smooth, so this ODE has a unique solution on the finite interval under consideration.  Since $Y([0,S])\subset\operatorname{int}K$, the limiting
exit probability in Theorem~B.9 of~\cite{li2022} is zero.
Then the stopped compensated process converges in
distribution to $Y$ on $[0,S]$ in the uniform path metric,
and therefore in probability since $Y$ is deterministic.  In particular,
\begin{equation}
 \sup_{0\le s\le S}
 \norm{\widehat Y^\eta(s\wedge\tau_\eta)-Y(s)}_{\F}
 \longrightarrow0
 \quad\text{in probability},
 \label{eq:stopped-uniform}
\end{equation}
where $\tau_\eta$ is the first slow exit time from $\operatorname{int}K$.

\medskip
\noindent\textbf{The stopping boundary is asymptotically irrelevant.}
Since $Y([0,S])$ is compact and lies in $\operatorname{int}K$,
\[
 d=\dist\bigl(Y([0,S]),(\operatorname{int}K)^c\bigr)>0.
\]
If $\tau_\eta\le S$, the stopped stochastic path has reached the complement of $\operatorname{int}K$, whereas $Y$ is still at least $d$ away from that complement.  Hence
\[
 \{\tau_\eta\le S\}
 \subseteq
 \left\{
 \sup_{0\le s\le S}
 \norm{\widehat Y^\eta(s\wedge\tau_\eta)-Y(s)}_{\F}
 \ge d
 \right\}.
\]
The probability of the event on the right tends to zero by \eqref{eq:stopped-uniform}.  Thus
\begin{equation}
 \Prob(\tau_\eta\le S)\longrightarrow0.
 \label{eq:no-exit}
\end{equation}
On $\{\tau_\eta>S\}$ the stopped and unstopped paths are identical up to time $S$, so \eqref{eq:stopped-uniform} and \eqref{eq:no-exit} imply
\begin{equation}
 \sup_{0\le s\le S}
 \norm{\widehat Y^\eta(s)-Y(s)}_{\F}
 \longrightarrow0
 \quad\text{in probability}.
 \label{eq:unstopped-uniform}
\end{equation}

\medskip
\noindent\textbf{Return from the compensated process to the actual iterate.}
From \eqref{eq:compensated}, at $s=S$ we have the exact identity
\begin{align*}
 W^\eta_{\lfloor S/\eta^2\rfloor}-\widehat Y^\eta(S)
 &=W^{\rm det}\!\left(
       \eta\lfloor S/\eta^2\rfloor;W_0\right)-\Phi(W_0).
\end{align*}
Moreover,
\[
 \eta\left\lfloor\frac S{\eta^2}\right\rfloor
 =\frac S\eta+O(\eta)\longrightarrow\infty.
\]
The deterministic trajectory converges to $\Phi(W_0)$, so the right side tends to zero deterministically.  Together with \eqref{eq:unstopped-uniform}, this proves \eqref{eq:actual-slow-limit}.
\end{proof}

We now derive a valid choice of the iteration count $N_\eta$ in \Cref{thm:main}.  Put
\begin{equation}
 t=\frac{\sigma^2}{2}s.
 \label{eq:time-change}
\end{equation}
Then \eqref{eq:slow-limit} becomes
\[
 \frac{dY}{dt}=-\operatorname{grad}_{\Gamma_y}J(Y),
\]
which is exactly the sharpness flow analyzed in \Cref{sec:sharpness-flow}.  To observe that flow at sharpness time $t=T$, one must take
\[
 s=\frac{2T}{\sigma^2}.
\]
Since slow time $s$ corresponds to $\lfloor s/\eta^2\rfloor$ stochastic iterations, the required number is
\begin{equation}
 N_\eta
 =\left\lfloor\frac{2T}{\sigma^2\eta^2}\right\rfloor.
 \label{eq:iteration-count-derived}
\end{equation}

\subsection{Completion of the noisy branch}

Assume only the full-row-rank condition on the common stacked initialization
$W_0$ in \eqref{eq:full-stack-init}.  By \Cref{prop:full-stack-clean-GF}, the
deterministic factor flow from this initialization converges to a feasible
endpoint $W_{\rm det}$ whose stacked factor state has full row rank.  By
\Cref{lem:full-stack-regular}, this endpoint is regular. 

Let $W^{\rm sh}(t)$ denote the projected sharpness flow starting from $W_{\rm det}$, and write
\[
 M^{\rm sh}(t)=U^{\rm sh}(t)V^{\rm sh}(t)^{\mathsf T}.
\]
By \Cref{prop:sharpness-global},
\[
 M^{\rm sh}(t)\longrightarrow M_\star.
\]
Given $\eps\in(0,1)$, choose a finite $T$ such that
\begin{equation}
 \norm{M^{\rm sh}(T)-M_\star}_{\F}
 \le\frac\eps2\norm{M_\star}_{\F}.
 \label{eq:choose-T}
\end{equation}
This is the only role of $T$ in the proof: it is a deterministic time at which the limiting sharpness flow is already accurate enough.

Let $\mathcal U$ be the open set of full-row-rank stacked
factor states defined in \Cref{prop:slow-coupling}.
By \Cref{prop:full-stack-clean-GF}, the deterministic
reference trajectory, together with its endpoint, is
a compact subset of $\mathcal U$.
Moreover, by \Cref{prop:global-regularity} and
\eqref{eq:weighted-det}, the sharpness flow retains full
stacked row rank at every finite time. In particular,
$\{W^{\rm sh}(t):0\le t\le T\}$ is a compact subset
of $\mathcal U$.
The union of these two compact sets is therefore contained
in the interior of some compact set $K\Subset\mathcal U$.
Importantly, $K$ only needs to contain the sharpness
trajectory up to time $T$, not its asymptotic limit.
The hypotheses of \Cref{prop:slow-coupling} are now
satisfied for slow horizon
\[
 S=\frac{2T}{\sigma^2}.
\]

By \Cref{prop:slow-coupling} and the time change \eqref{eq:time-change},
\[
 W^\eta_{N_\eta}\longrightarrow W^{\rm sh}(T)
 \quad\text{in probability},
 \qquad
 N_\eta=\left\lfloor\frac{2T}{\sigma^2\eta^2}\right\rfloor.
\]
The continuous mapping theorem implies that
\[
 U_{N_\eta}V_{N_\eta}^{\mathsf T}\longrightarrow M^{\rm sh}(T)
 \quad\text{in probability}.
\]
Consequently, for the prescribed $\delta\in(0,1)$, every sufficiently small $\eta>0$ satisfies
\begin{equation}
 \Prob\!\left(
 \norm{U_{N_\eta}V_{N_\eta}^{\mathsf T}-M^{\rm sh}(T)}_{\F}
 \le\frac\eps2\norm{M_\star}_{\F}
 \right)\ge1-\delta.
 \label{eq:product-success}
\end{equation}
On the event in \eqref{eq:product-success}, \eqref{eq:choose-T} gives
\begin{align*}
 \norm{U_{N_\eta}V_{N_\eta}^{\mathsf T}-M_\star}_{\F}
 &\le
 \norm{U_{N_\eta}V_{N_\eta}^{\mathsf T}-M^{\rm sh}(T)}_{\F}
 +\norm{M^{\rm sh}(T)-M_\star}_{\F}\\
 &\le\frac\eps2\norm{M_\star}_{\F}
      +\frac\eps2\norm{M_\star}_{\F}\\
 &=\eps\norm{M_\star}_{\F}.
\end{align*}
This proves part~(b) on every fixed sensing instance satisfying the deterministic assumptions of the sharpness-flow analysis.

\subsection{Proof of \Cref{thm:main}}
\label{subsec:proof_of_main}

Fix the common initialization \(U_0,V_0\) from the statement of
\Cref{thm:main}, chosen independently of the sensing matrices, and
use the normalization \eqref{eq:proof-normalized-grams}.  By the final
estimates in \Cref{subsec:clean-conclusion}, there is a deterministic
large-initialization threshold depending only on $\kappa_{\rm init}$ and the
fixed problem parameters, not on the realized sensing matrices.  This
threshold will be imposed only for part~(a); part~(b) uses only the
full-row-rank condition on the stacked initialization in
\eqref{eq:full-stack-init}.

We now collect the random events for this fixed initialization.  First, the
vectorized Gaussian sensing matrix is an \(n\times(d_1d_2)\) Gaussian matrix.
Since \(n\le d_1d_2/2<d_1d_2\), it has row rank \(n\) almost surely.  Thus
\(\mathcal A\mathcal A^*\) is invertible almost surely, as required throughout
the deterministic analysis.

Second, \Cref{prop:weighted-recovery} gives, under
\(n\ge Cr(d_1+d_2)\), an event of probability at least
\begin{equation}
 1-Ce^{-cn}
 \label{eq:event-weighted-recovery}
\end{equation}
on which \(S_L,S_R\) are positive definite and \(M_\star\) is the unique
minimizer of the weighted nuclear-norm program \eqref{eq:weighted-program}.

Third, the transversality property of \Cref{prop:transversality} fails only
on a Lebesgue-null set of sensing maps and therefore has probability one
under the Gaussian law.

Fourth, \Cref{lem:clean-gaussian-conditioning} gives an event of probability
at least
\begin{equation}
 1-Ce^{-cn}
 \label{eq:event-clean-conditioning}
\end{equation}
on which the deterministic conditioning bounds
\eqref{eq:clean-mu-event}--\eqref{eq:clean-residual-event} hold.  If
$\alpha_{\rm init}$ is above the deterministic threshold just described, the
uniform estimates in \Cref{subsec:clean-conclusion} imply that the hypotheses
of \Cref{prop:clean-GD} hold throughout this event for every
$0<\eta\le\eta_{\rm GD}(\alpha)$.

Fifth, for the present fixed initialization, \Cref{prop:Mlin-bad} gives an
event of probability at least
\begin{equation}
 1-2e^{-c(d_1d_2-n)}-e^{-cd_1d_2}
 \label{eq:event-bad-clean}
\end{equation}
on which, because \(n\le d_1d_2/2\),
\begin{equation}
 \norm{M_{\rm lin}-M_\star}_{\F}
 \ge\frac1{\sqrt8\,\kappa_{\rm init}}
      \norm{M_\star-M_0}_{\F}.
 \label{eq:bad-clean-final}
\end{equation}

Intersect the three high-probability events
\eqref{eq:event-weighted-recovery}, \eqref{eq:event-clean-conditioning}, and
\eqref{eq:event-bad-clean} with the two probability-one events.  A union
bound gives probability at least
\[
 1-Ce^{-cn}-2e^{-c(d_1d_2-n)}-e^{-cd_1d_2}.
\]
Since \(n\le d_1d_2/2\), the last two exponential terms are also bounded by
constant multiples of \(e^{-cn}\).  After adjusting the universal constants,
the intersection therefore has probability at least \(1-Ce^{-cn}\), as
stated in \Cref{thm:main}.

On every sensing instance in this common event, if
$\alpha_{\rm init}$ is above the deterministic threshold, the conclusion of
\Cref{subsec:clean-conclusion} applies.  Consequently, for every
\(0<\eta\le\eta_{\rm GD}(\alpha)\), deterministic full-batch gradient descent
with factor step \(\eta\) converges to an exact interpolator and
\[
 \frac{\norm{\widehat M_{\rm GD}(\alpha,\eta)-M_\star}_{\F}}
      {\norm{M_\star}_{\F}}
 \ge\frac1{4\sqrt2\,\kappa_{\rm init}}\,
      \frac{\norm{M_\star-M_0}_{\F}}{\norm{M_\star}_{\F}}.
\]

Now fix any \(\sigma>0\) and any \(\eps,\delta\in(0,1)\).  By
\Cref{prop:full-stack-clean-GF}, the deterministic factor flow from the common
initialization converges to a full-row-rank interpolating stack, with no
large-initialization assumption.  All four fixed-instance assumptions listed
at the beginning of \Cref{sec:sharpness-flow} are therefore available.  The
argument of the preceding subsection produces a finite \(T\) such that, for
all sufficiently small \(\eta>0\),
\[
 \Prob\!\left(
 \frac{\norm{U_{N_\eta}V_{N_\eta}^{\mathsf T}-M_\star}_{\F}}
      {\norm{M_\star}_{\F}}
 \le\eps
 \right)\ge1-\delta,
 \qquad
 N_\eta=\left\lfloor\frac{2T}{\sigma^2\eta^2}\right\rfloor.
\]
The noisy conclusion holds on an interval of all sufficiently small positive
steps.  If the hypothesis of part~(a) on $\alpha_{\rm init}$ is also imposed,
the deterministic conclusion holds whenever
\(\eta\le\eta_{\rm GD}(\alpha)\), and the intersection again contains all
sufficiently small positive \(\eta\).  The required smallness may depend on
the fixed initialization (and, for the noisy branch, on
$\eps,\delta,\sigma$), consistent with the statement of the theorem.  The
probability in part~(b) is conditional on the already fixed sensing instance,
so it concerns only the random indices and label perturbations used by the
algorithm.

Thus part~(b) holds for every full-stack-rank common initialization, while
part~(a) holds under its additional large-initialization hypothesis, on the
same sensing event.  This completes the proof of \Cref{thm:main}.

\section{Additional results}
\label{sec:additional}
In this section, we collect
a number of standard results that we use throughout
the rest of the paper.

\subsection{High-probability results}
\label{subsec:high_prob_results}
The main point of this
section is to show that on a single high-probability event, $M_\star$ is the unique minimizer of \eqref{eq:weighted-program}.  The only external probabilistic input is the Gaussian matrix-deviation estimate stated in Appendix~\ref{app:gaussian-tools}; everything after the two concentration events is deterministic.

Normalize the marginal matrices by their expectations:
\begin{equation}
 \overline S_L=\frac{S_L}{d_2},
 \qquad
 \overline S_R=\frac{S_R}{d_1}.
 \label{eq:normalized-marginals}
\end{equation}
Define the whitened sensing map
\begin{equation}
 \widetilde{\mathcal A}(X)
 =\mathcal A(\overline S_L^{-1/2}X\overline S_R^{-1/2}).
 \label{eq:whitened-map}
\end{equation}
Under the same change of variables, the target becomes
\[
 \widetilde M_\star=\overline S_L^{1/2}M_\star\overline S_R^{1/2}.
\]
Since
\[
 S_L^{1/2}MS_R^{1/2}
 =\sqrt{d_1d_2}\,\overline S_L^{1/2}M\overline S_R^{1/2},
\]
the irrelevant scalar $\sqrt{d_1d_2}$ shows that uniqueness in \eqref{eq:weighted-program} is equivalent to uniqueness of $\widetilde M_\star$ for ordinary nuclear-norm minimization under the constraint $\widetilde{\mathcal A}(X)=\widetilde{\mathcal A}(\widetilde M_\star)$.

\paragraph*{The two Gaussian concentration events.}

\begin{lemma}[Marginal covariance concentration]\label{lem:Wishart}
Fix $0<\rho<1/2$.  If
\[
 nd_2\ge C\rho^{-2}d_1,
 \qquad
 nd_1\ge C\rho^{-2}d_2,
\]
then, with probability at least
\[
 1-2e^{-c\rho^2nd_2}-2e^{-c\rho^2nd_1},
\]
we have
\begin{equation}
 \norm{\overline S_L-I_{d_1}}_{\op}\le\rho,
 \qquad
 \norm{\overline S_R-I_{d_2}}_{\op}\le\rho.
 \label{eq:Wishart-event}
\end{equation}
\end{lemma}

\begin{proof}
We prove the left inequality; the right one is identical after interchanging $d_1$ and $d_2$.
Form the $d_1\times nd_2$ Gaussian matrix
\[
 G_L=[A_1\;A_2\;\cdots\;A_n].
\]
Then 
\[
 \overline S_L=\frac1{nd_2}G_LG_L^{\mathsf T}.
\]

By the Gaussian singular-value deviation bound
\cite[Corollary~5.35]{vershynin2012}, with probability at least  
$1-2e^{-t^2/2}$,
\[
 \sqrt{nd_2}-\sqrt{d_1}-t
 \le\sigma_{\min}(G_L)
 \le\sigma_{\max}(G_L)
 \le\sqrt{nd_2}+\sqrt{d_1}+t.
\]
Choose $t=c_0\rho\sqrt{nd_2}$ with $c_0$ sufficiently small.  If the
sample-size inequality is satisfied with a sufficiently large numerical
constant, then
\[
 \sqrt{d_1}+t\le\frac\rho3\sqrt{nd_2}.
\]
Hence every singular value of $G_L/\sqrt{nd_2}$ lies in
$[1-\rho/3,1+\rho/3]$.  Squaring, and using $\rho<1/2$,
\[
 1-\rho\le(1-\rho/3)^2
 \le\lambda_j(\overline S_L)
 \le(1+\rho/3)^2\le1+\rho.
\]
This is the desired left-marginal bound.  The same proof for
$[A_1^{\mathsf T}\;\cdots\;A_n^{\mathsf T}]$ gives the right-marginal bound, and a union bound gives the stated probability.
\end{proof}

\paragraph*{Recovery under nuclear-norm minimization.}
A linear map $\mathcal C$ has rank-$s$ restricted isometry constant at most $\delta$ if
\begin{equation}
 (1-\delta)\norm X_{\F}^2
 \le\frac1n\norm{\mathcal C(X)}_2^2
 \le(1+\delta)\norm X_{\F}^2
 \quad\text{for every }\rank X\le s.
 \label{eq:RIP-def}
\end{equation}

The following fact is standard~\cite[Theorem 2.3]{candesplan2011}.

\begin{lemma}[Gaussian rank RIP]\label{lem:Gaussian-RIP}
For $0<\delta<1$, if
\[
 n\ge C\delta^{-2}s(d_1+d_2),
\]
then the Gaussian sensing map $\mathcal A$ satisfies \eqref{eq:RIP-def} with probability at least
$1-2e^{-c\delta^2n}$.
\end{lemma}

\begin{lemma}[RIP after data-dependent whitening]\label{lem:RIP-transfer}
Suppose \eqref{eq:Wishart-event} holds and $\mathcal A$ has rank-$s$ RIP constant $\delta$.  Then every rank-at-most-$s$ matrix $X$ satisfies
\begin{equation}
 \frac{1-\delta}{(1+\rho)^2}\norm X_{\F}^2
 \le\frac1n\norm{\widetilde{\mathcal A}(X)}_2^2
 \le\frac{1+\delta}{(1-\rho)^2}\norm X_{\F}^2.
 \label{eq:whitened-RIP-general}
\end{equation}
In particular, with $\rho=\delta=1/20$,
\begin{equation}
 \frac45\norm X_{\F}^2
 \le\frac1n\norm{\widetilde{\mathcal A}(X)}_2^2
 \le\frac65\norm X_{\F}^2,
 \label{eq:whitened-RIP}
\end{equation}
so $\widetilde{\mathcal A}$ has rank-$s$ RIP constant at most $1/5$.
\end{lemma}

\begin{proof}
Put
\[
 Y=\overline S_L^{-1/2}X\overline S_R^{-1/2}.
\]
The transformation is invertible and preserves rank.  On \eqref{eq:Wishart-event}, the eigenvalues of both normalized marginals lie in $[1-\rho,1+\rho]$, so
\[
 \frac1{1+\rho}\norm X_{\F}
 \le\norm Y_{\F}
 \le\frac1{1-\rho}\norm X_{\F}.
\]
Since $\widetilde{\mathcal A}(X)=\mathcal A(Y)$, applying the RIP of $\mathcal A$ to $Y$ yields \eqref{eq:whitened-RIP-general}.  Substituting $\rho=\delta=1/20$ gives bounds stronger than $4/5$ and $6/5$, which proves \eqref{eq:whitened-RIP}.
\end{proof}

\begin{proposition}[Unique weighted recovery at optimal sample order]\label{prop:weighted-recovery}
There are numerical constants $C,c>0$ such that, if
\[
 Cr(d_1+d_2)\le n\le d_1d_2,
\]
then with probability at least $1-Ce^{-cn}$,
$S_L,S_R\succ0$ and $M_\star$ is the unique minimizer of \eqref{eq:weighted-program}.
\end{proposition}

\begin{proof}
Choose
\[
 \rho=\delta=\frac1{20},
 \qquad
 s=6r.
\]
For a sufficiently large numerical constant in the sample lower bound, the hypotheses of \Cref{lem:Wishart,lem:Gaussian-RIP} hold.  Work on the intersection of those two events.  By \Cref{lem:RIP-transfer}, for every matrix $X$ of rank
at most $6r$,
\[
 \frac{\sqrt{1-\delta}}{1+\rho}\norm X_{\F}
 \le \frac{1}{\sqrt n}
       \norm{\widetilde{\mathcal A}(X)}_2
 \le \frac{\sqrt{1+\delta}}{1-\rho}\norm X_{\F}.
\]
For $\rho=\delta=1/20$, the lower constant is strictly
larger than $9/10$ and the upper constant is strictly
smaller than $11/10$. Thus the normalized whitened map
satisfies the rank-$5r$ restricted isometry condition
of \cite[Theorem 3.3]{recht2010} with constant strictly
smaller than $1/10$. Then, $\widetilde M_\star$ is the unique solution of
\[
 \min_{\widetilde{\mathcal A}(X)=y}\norm X_*.
\]
Undoing the invertible whitening transformation shows
that $M_\star$ is the unique minimizer of
\eqref{eq:weighted-program}. The marginal covariance
event also gives $S_L,S_R\succ0$.

The failure probability is at most the sum of the Wishart and RIP failure probabilities.  Under $n\ge Cr(d_1+d_2)$ these are bounded by $Ce^{-cn}$ after changing numerical constants.  No independence between the events is needed.
\end{proof}

\subsection{External results used in the proof}
\label{app:external-results}

This section records some standard results
that are useful especially
for our proof, following~\cite{li2022},
of the convergence of SGD with label noise in probability.
We
state only the versions needed in the main argument.  Each subsection first
gives the mathematical statement, then explains any terminology that is not
standard and finally indicates where the result is used.

\paragraph*{Gaussian singular values and matrix deviation}
\label{app:gaussian-tools}

We use two standard facts about Gaussian matrices; see
\cite[Chapters~4 and~9]{vershynin2018}.

\begin{proposition}[Extreme singular values of a Gaussian matrix]
\label{prop:external-gaussian-sv}
Let $G\in\R^{a\times b}$ have independent $N(0,1)$ entries, with $a\le b$.
Then, for every $t\ge0$, with probability at least $1-2e^{-t^2/2}$,
\[
 \sqrt b-\sqrt a-t
 \le \sigma_{\min}(G)
 \le \sigma_{\max}(G)
 \le \sqrt b+\sqrt a+t.
\]
\end{proposition}

For the second statement, let $T\subset\R^D$ be a symmetric set, meaning
$T=-T$.  Its \emph{Gaussian width} is
\[
 w(T)=\E\sup_{x\in T}\ip{g}{x},
 \qquad g\sim N(0,I_D).
\]
The width is a measure of the effective size of $T$: a set with many possible
directions has larger Gaussian width.

\begin{proposition}[Gaussian matrix deviation on a set]
\label{prop:external-matrix-deviation}
There are numerical constants $c,C>0$ such that the following holds.  Let
$G\in\R^{n\times D}$ have independent $N(0,1)$ entries and let
$T\subset\{x\in\R^D:\norm{x}_2=1\}$ be symmetric.  Then, for every $u\ge0$,
with probability at least $1-2e^{-cu^2}$,
\[
 \sup_{x\in T}
 \left|\norm{Gx}_2-\sqrt n\right|
 \le C\bigl(w(T)+u\bigr).
\]
\end{proposition}

{\it Use in this proof:}
\Cref{prop:external-gaussian-sv} is used in
\Cref{lem:Wishart} to control the two empirical marginal covariance matrices.
\Cref{prop:external-matrix-deviation} is used in
\Cref{lem:Gaussian-RIP} with $T$ equal to the unit-Frobenius-norm matrices of
rank at most $s$.

\paragraph*{Parametric transversality}
\label{app:parametric-transversality}

We use the following standard form of the parametric transversality theorem;
see \cite{hirsch1976}.

For a smooth map $H:X\to\R^n$ defined on a smooth manifold $X$, the value
$0\in\R^n$ is called a \emph{regular value} if, at every $x$ satisfying
$H(x)=0$, the derivative $DH(x)$ maps the tangent space $T_xX$ onto all of
$\R^n$.  In this special case, saying that $H$ is \emph{transverse to $0$}
means exactly the same thing.  ``Onto'' means that every vector in the target
space is the derivative of some admissible perturbation in the domain.

\begin{proposition}[Parametric transversality, form used here]
\label{prop:external-transversality}
Let $P$ be a finite-dimensional Euclidean parameter space, let $X$ be a smooth
manifold, and let
\[
 F:P\times X\to\R^n
\]
be smooth.  Suppose that for every $(p,x)\in P\times X$, the derivative with
respect to the parameter,
\[
 D_pF(p,x):P\to\R^n,
\]
is onto.  Then, for Lebesgue-almost every fixed parameter $p\in P$, the map
$F_p(x)=F(p,x)$ has $0$ as a regular value.  Equivalently, whenever
$F(p,x)=0$, the derivative $D_xF(p,x):T_xX\to\R^n$ is onto.
\end{proposition}

{\it Use in this proof:}
In \Cref{prop:transversality}, the parameter $p$ is the sensing map
$\mathcal A$, the state $x$ is a fixed-rank matrix $M$, and
$F(\mathcal A,M)=\mathcal A(M-M_\star)$.  The proof there explicitly shows
that $D_{\mathcal A}F$ is onto, so
\Cref{prop:external-transversality} gives the required generic
regularity of every incorrect fixed-rank exact fit.

\paragraph*{The Kurdyka--\L{}ojasiewicz inequality}
\label{app:kl}

The convergence argument uses the Kurdyka--\L{}ojasiewicz (KL) inequality for
semialgebraic functions; see \cite{bolte2007}.  The cited theorem is phrased
using Clarke subgradients; it implies the form below for the limiting
subdifferential used in this proof.  The compact version follows by
uniformizing the pointwise inequality over a finite cover of the compact set.

A function $f$ is \emph{lower semicontinuous} if
$f(x)\le\liminf_j f(x_j)$ whenever $x_j\to x$; informally, its value cannot
jump downward at a limit.  A set is \emph{semialgebraic} if it can be described by finitely many
polynomial equalities and inequalities, together with finitely many unions and
intersections.  A function is semialgebraic when its graph is semialgebraic.
For a closed constraint set $C$, its indicator function is
\[
 \iota_C(x)=
 \begin{cases}
  0,&x\in C,\\
  +\infty,&x\notin C.
 \end{cases}
\]
Thus minimizing $J+\iota_C$ is the same as minimizing $J$ subject to $x\in C$.
The \emph{limiting subdifferential} $\partial f(x)$ is the standard generalized
gradient used for nonsmooth constrained optimization.  At a smooth point of a
constraint manifold $C$,
\[
 \partial(J+\iota_C)(x)=\nabla J(x)+N_C(x),
\]
where $N_C(x)$ is the normal space to $C$.  We write
$\dist(0,\partial f(x))=\inf\{\norm{v}_2:v\in\partial f(x)\}$.

\begin{proposition}[Uniform KL inequality on a compact level set]
\label{prop:external-kl}
Let $f$ be a lower-semicontinuous semialgebraic function and let
$\Omega$ be a compact set on which $f$ is finite and constant, with value
$f_\star$.  Then there are a neighborhood $\mathcal V$ of $\Omega$, a number
$\eta>0$, and an increasing concave function
$\varphi:[0,\eta)\to\R_+$ such that $\varphi(0)=0$, $\varphi$ is $C^1$ on
$(0,\eta)$, $\varphi'(s)>0$, and
\[
 \varphi'\bigl(f(x)-f_\star\bigr)
 \dist\bigl(0,\partial f(x)\bigr)\ge1
\]
whenever $x\in\mathcal V$ and
$f_\star<f(x)<f_\star+\eta$.
\end{proposition}

{\it Use in this proof:}
We apply \Cref{prop:external-kl} in
\Cref{prop:KL-convergence} to
$f=J+\iota_{\Gamma_y}$ and to the compact cluster set of the sharpness-flow
trajectory.  Since $J$ and the equations defining $\Gamma_y$ are polynomial,
this $f$ is semialgebraic.  The resulting inequality is exactly
\eqref{eq:KL-used}.

\bibliographystyle{alpha}
\bibliography{references}

\end{document}